\documentclass[journal]{IEEEtran}
\usepackage{placeins}

\usepackage{tablefootnote}
\usepackage{booktabs}
\usepackage{array}
\usepackage{cite}
\usepackage{amsmath,amssymb,amsfonts}
\usepackage{algorithmic}
\usepackage{graphicx}
\usepackage{overpic}
\usepackage{textcomp}
\usepackage[table]{xcolor}
\usepackage{algorithm}
\usepackage{pgfplots}
\usepackage{epstopdf}
\usepackage[T1]{fontenc}
\usepackage{url}
\usepackage{float}
\usepackage[hidelinks]{hyperref} 
\hypersetup{pdfauthor={Praveen Kumar, K. R. Guruprasad, Tushar Sandhan},pdftitle={Human-Inspired Perception Memory for Service Robots: Learning Places and Exit Views from a Single Guided Tour}}
\usepackage{multirow}
\usepackage{hhline}
\usepackage{setspace}
\usepackage{pdfpages} 
\pgfplotsset{width=\linewidth,compat=1.9}
\def\BibTeX{{\rm B\kern-.05em{\sc i\kern-.025em b}\kern-.08em
    T\kern-.1667em\lower.7ex\hbox{E}\kern-.125emX}}

\newcolumntype{V}{!{\color{red}\vrule}c}
\newcolumntype{W}{c!{\color{red}\vrule}}

\usetikzlibrary{positioning,arrows.meta,fit,backgrounds,calc}
\usepackage{amsthm}
\newtheorem{definition}{Definition}
\newtheorem{proposition}{Proposition}

\DeclareMathOperator{\wrap}{wrap}
\graphicspath{{figures/}}

\begin{document}

\title{Human-Inspired Perception Memory for Service Robots: Learning Places and Exit Views from a Single Guided Tour}

\author{Praveen~Kumar,~\IEEEmembership{Member,~IEEE},
K.~R.~Guruprasad,~\IEEEmembership{Senior~Member,~IEEE},
and~Tushar~Sandhan,~\IEEEmembership{Senior~Member,~IEEE}%
\thanks{This work has been submitted to the IEEE for possible publication. Copyright may be transferred without notice, after which this version may no longer be accessible.}%
\thanks{Praveen Kumar and Tushar Sandhan are with the Perception \& Intelligence Lab, Department of Electrical Engineering, Indian Institute of Technology Kanpur, Kanpur 208016, India (e-mail: praveenk20@iitk.ac.in; sandhan@iitk.ac.in). K. R. Guruprasad is with the Department of Engineering Design, Indian Institute of Technology Madras, Chennai 600036, India (e-mail: krgprao@iitm.ac.in). Corresponding author: Praveen Kumar.}%
\thanks{This article has supplementary material provided by the authors: a PDF document with an alternative execution of exit frames, grounding and experimental details, and the complete results of the three test scenarios (Sections~S1--S4, Fig.~S1, Tables~S1--S8).}
}
\markboth{Kumar \MakeLowercase{\textit{et al.}}: Human-Inspired Perception Memory for Service Robots}{Kumar \MakeLowercase{\textit{et al.}}: Human-Inspired Perception Memory for Service Robots}
\maketitle

\begin{abstract}
A service robot should work like a new assistant: once shown the workplace, it remembers what is where and which door leads where, and afterwards needs only a short request such as ``bring a glass of water''. We present a perception memory that a robot learns in one guided tour. Each node is a $360^\circ$ image set at a decision point, with its name and a text file of visible objects and passages written by a vision-language model (VLM); each directed edge stores an \emph{exit view}, the frame to face to leave toward the neighbour. Requests are grounded by text lookup and planned with Dijkstra's algorithm. Edges come from the tour order, exit views from a focus-of-expansion test and from depth, and the remaining cases from a VLM under a blind voting protocol. We validate the memory in three test scenarios. For 12 places of a building recorded with a smartphone, edge precision is 100\%, recall 70.6\%, and 94.4\% of the decided exits are correct. For 27 places of a simulated house scanned by an RGB-D robot, precision is 100\%, with 94.4\% of the exits within one frame, and 13 of 17 instructed goals were reached in closed loop. For 15 places recorded by a real Clearpath Husky A200 with an Intel RealSense D435i, view directions, focal length and the relations between places are recovered from images and depth without odometry. In three real environments of up to $200\times140$\,m, 100 of 128 instructed tasks reached the goal (78.1\%, SPL 0.68). The source code and dataset will be publicly available.
\end{abstract}

\renewcommand{\abstractname}{Note to Practitioners}
\begin{abstract}
Service robots in offices, laboratories and homes usually depend on maps that specialists prepare and maintain, and users must refer to places by coordinates or predefined labels. This paper offers a simpler way to prepare a building: an administrator guides the robot through it once and names each stop. The robot captures panoramic images, lists the visible objects and passages, and links neighbouring places by the view that shows the way between them, so that everyday requests can be turned into routes without coordinates. Stops should be placed where neighbouring places are visible, typically at doorways: in the simulated house, 90\% of mutually visible place pairs were connected, but only 8\% of the others. Uncertain views are passed to a vision-language model only under a blind voting protocol, because single answers vary between trials. Map construction was evaluated in two real buildings and in simulation; complete navigation tasks were executed in simulation and on a real robot in three indoor and outdoor environments, where 78\% of 128 tasks reached the goal.
\end{abstract}

\renewcommand{\abstractname}{Abstract}

\begin{IEEEkeywords}
Service robots, topological maps, vision-language models, robot memory, natural-language instruction, focus of expansion, route planning.
\end{IEEEkeywords}

\section{Introduction}
Consider a new assistant in a house. On the first day, the owner walks through the house and says ``This is the kitchen, the glasses are in this cupboard, the study is behind this door''. Some days later the owner says only ``bring a glass of water'', and the assistant goes to the kitchen, takes a glass from the cupboard and brings it, because it remembers both \emph{what} is where and \emph{which way} leads there. The owner's effort is high on the first day and low afterwards. We want a service robot that behaves in the same way: it is shown the workplace once and builds a memory that it can use and update, so that later instructions can be short and natural.

Kumar \emph{et al.}~\cite{kumar2026multitask} proposed a mobile robot that follows instructions such as ``move five metres forward, then turn right at the statue and stop near the pharmacy'': a large language model translates the instruction into geometric and visual sub-goals that the robot executes relative to its current position, without a drift-prone global map. That robot, however, knows nothing about the places and objects of its environment, so every instruction must describe the route. This paper addresses that gap with a memory of the environment.

The usual memory of a mobile robot is a metric map built by simultaneous localisation and mapping (SLAM)~\cite{durrant2006slam,cadena2016past,mur2017orbslam2}. It supports accurate planning but encodes free space rather than the places and objects people talk about, and it needs consistent poses across the whole building. Language-grounded maps attach vision-language features or object labels to metric maps or 3D scene graphs~\cite{huang2023vlmaps,chen2023nlmap,gu2024conceptgraphs,werby2024hovsg,rana2023sayplan,chang2024goat} and inherit the need for posed RGB-D data. Topological memories avoid a global frame~\cite{kuipers2000ssh,goedeme2007omni,savinov2018sptm,shah2021ving,chiang2024mobilityvla}, but most store many frames of a video and learn which frames are close; they do not record, in a form a person can check, which way leads from one place to another.

We propose a \emph{perception memory map} built on a simple observation: at a decision point, the robot only needs to know \emph{which way to face} to continue toward a neighbouring place. The map is a directed graph. A node is a $360^\circ$ set of frames captured at a decision point, with a text file written by a vision-language model (VLM) that lists stable objects, movable objects and passage frames (frames that look into a door, corridor, lift or staircase). A directed edge from $u$ to $v$ stores one frame of $u$, the \emph{exit frame}, which shows the way to $v$; the scene it shows is the \emph{exit view}. A route found by Dijkstra's algorithm~\cite{dijkstra1959} with unit weights is then a list of exit frames, and the text files answer ``where is the drone?'' without reprocessing images.

The difficulty is to build the edges reliably with little human effort. Connectivity comes from the tour: two places captured one after the other are connected. The exit frames are found from image geometry: matched features between a frame of $u$ and a frame of $v$ expand radially from one point, the focus of expansion (FOE)~\cite{longuet1980interpretation}, only if one camera stands ahead of the other, and the FOE gives the bearing of one place seen from the other. Cases that geometry cannot settle are passed to a VLM under a blind protocol that keeps the model's prior knowledge and answer-position bias~\cite{zheng2023judging,zheng2024selection} out of the decision.

The contributions of this paper are:
\begin{enumerate}
\item A perception memory map in which nodes are $360^\circ$ frame sets with VLM-written text and directed edges are exit frames; planning is a unit-weight shortest-path search whose output is a sequence of images to face, without a global metric map.
\item A construction method that takes connectivity from the tour order and selects exit frames by an FOE test with de-rotation, radial-concurrency, expansion, coverage and neighbourhood checks, a passage-frame prior and a direction-consistency rule.
\item A blind VLM adjudication protocol (anonymised, shuffled images, explicit abstention, required evidence, agreement of independent trials) that fills unknown exits and judges untravelled candidate edges.
\item A validation in three test scenarios---a building recorded with a smartphone, a simulated RGB-D robot executing instructions end to end, and a real robot tour without odometry---with ablations and edge, exit, route and task-level metrics, and a closed-loop evaluation on the real robot in three further environments with success rate and SPL.
\end{enumerate}

Section~\ref{sec:related} reviews related work. Section~\ref{sec:map} defines the map, Section~\ref{sec:construction} describes its construction, and Section~\ref{sec:service} describes its use for instructions. Section~\ref{sec:experiments} reports the three test scenarios and the closed-loop evaluation in three real environments, and Section~\ref{sec:discussion} discusses limitations.

\section{RELATED WORK}
\label{sec:related}
\subsection{Topological and Appearance-Based Navigation}
Topological maps represent places and the actions that connect them. The Spatial Semantic Hierarchy~\cite{kuipers2000ssh} separates control laws that move between distinctive places from the topological graph of those places. Appearance-based methods store images at nodes: Goedem\'e \emph{et al.}~\cite{goedeme2007omni} built topological maps from omnidirectional images and navigated by visual servoing between them, and visual teach-and-repeat~\cite{furgale2010vtr} lets a robot repeat a taught path using stored keyframes. Learning-based methods build graphs of observations from exploration video and learn which observations are reachable from each other: SPTM~\cite{savinov2018sptm}, Neural Topological SLAM~\cite{chaplot2020nts}, ViNG~\cite{shah2021ving} and NoMaD~\cite{sridhar2024nomad}. These graphs are dense (one node per recorded frame or per few frames), they are built for goal images rather than for language, and the direction of travel is implicit in a learned policy. Our nodes are placed only at decision points, and the direction to each neighbour is stored explicitly as one image that a person can inspect.

\subsection{Language-Grounded Maps}
VLMaps~\cite{huang2023vlmaps} fuses vision-language features into a top-down metric grid; NLMap~\cite{chen2023nlmap} builds a queryable map of object proposals with their positions; ConceptGraphs~\cite{gu2024conceptgraphs} and HOV-SG~\cite{werby2024hovsg} build open-vocabulary 3D scene graphs from posed RGB-D sequences; SayPlan~\cite{rana2023sayplan} lets an LLM plan over a 3D scene graph; GOAT~\cite{chang2024goat} keeps a lifelong instance-level semantic memory for multimodal goals; VLFM~\cite{yokoyama2024vlfm} scores exploration frontiers with a vision-language model. These systems ground language precisely in space but need accurate poses, depth fusion and, in most cases, a GPU at run time. Our map stores language in plain text files per node and stores no metric coordinates.

\subsection{Memory for Language-Instructed Robots}
Long-horizon memories such as ReMEmbR~\cite{anwar2024remembr}, Embodied-RAG~\cite{xie2024embodiedrag} and DynaMem~\cite{liu2024dynamem} store captions or features of what the robot saw, indexed by time and position, and retrieve them for questions or goals. LM-Nav~\cite{shah2023lmnav} combines an LLM, a vision-language model and a topological graph of images to follow route instructions. Closest to our setting is Mobility VLA~\cite{chiang2024mobilityvla}: a demonstration tour video is given to a long-context VLM, which selects the goal frame for an instruction, and a topological graph built from structure-from-motion poses of the tour frames (COLMAP) is used for low-level navigation; the authors report a VLM inference time of about 10--30\,s per instruction. Our work shares the idea of a demonstration tour, but keeps a compact memory (one node per decision point instead of hundreds of frames), answers object queries by text lookup, and builds the graph without structure-from-motion poses. Long-term deployment of service robots in everyday environments was studied in the STRANDS project~\cite{hawes2017strands}, which motivates memories that can be updated when the environment changes.

\subsection{Place Recognition and Relative Direction}
Place recognition methods such as NetVLAD~\cite{arandjelovic2016netvlad} and AnyLoc~\cite{keetha2024anyloc} decide \emph{whether} two images show the same place; they do not say in which direction another place lies. The relative direction between two calibrated views can be obtained from the essential matrix~\cite{hartley2003mvg}, but with the small baseline-to-depth ratios, repeated structures and narrow fields of view typical of corridors this estimate is fragile. For a forward translation, the image motion of static points is radial about the focus of expansion~\cite{longuet1980interpretation}; we turn this property into a test that a frame looks toward another node, with additional constraints that reject the repeated-texture matches that break essential-matrix estimation.

\subsection{Vision-Language Models as Judges}
Language models used as judges are known to prefer answers by their position or label rather than their content~\cite{zheng2023judging,zheng2024selection}. Our blind protocol relabels and shuffles images in every trial, hides place names, allows ``none'', and accepts only answers that agree across trials.

Table~\ref{tab:related} summarises the differences that matter for our setting.

\begin{table*}[t]
\centering
\caption{Representative memories for navigation, compared on the properties relevant to a service robot that is shown its workplace once. Entries describe the cited systems as published.}
\label{tab:related}
\footnotesize
\renewcommand{\arraystretch}{1.12}
\setlength{\tabcolsep}{3.5pt}
\begin{tabular}{llllll}
\toprule
\textbf{Method} & \textbf{Memory unit} & \textbf{Global poses} & \textbf{Direction between places} & \textbf{Language access} & \textbf{Editable by hand}\\
\midrule
SPTM~\cite{savinov2018sptm}, ViNG~\cite{shah2021ving} & frames of a video & no & learned policy & -- & no\\
Visual teach \& repeat~\cite{furgale2010vtr} & keyframes of one path & local (relative) & stored path & -- & no\\
VLMaps~\cite{huang2023vlmaps} & metric grid + features & yes & metric planner & embedding query & no\\
ConceptGraphs~\cite{gu2024conceptgraphs}, HOV-SG~\cite{werby2024hovsg} & 3D scene graph & yes & metric planner & embedding/LLM & partly\\
Mobility VLA~\cite{chiang2024mobilityvla} & tour frames + graph & yes (SfM) & graph of posed frames & long-context VLM & no\\
\textbf{Ours} & \textbf{$360^\circ$ node + text file} & \textbf{no} & \textbf{exit frame per directed edge} & \textbf{text lookup / LLM} & \textbf{yes (text files)}\\
\bottomrule
\end{tabular}
\end{table*}

\section{PERCEPTION MEMORY MAP}
\label{sec:map}

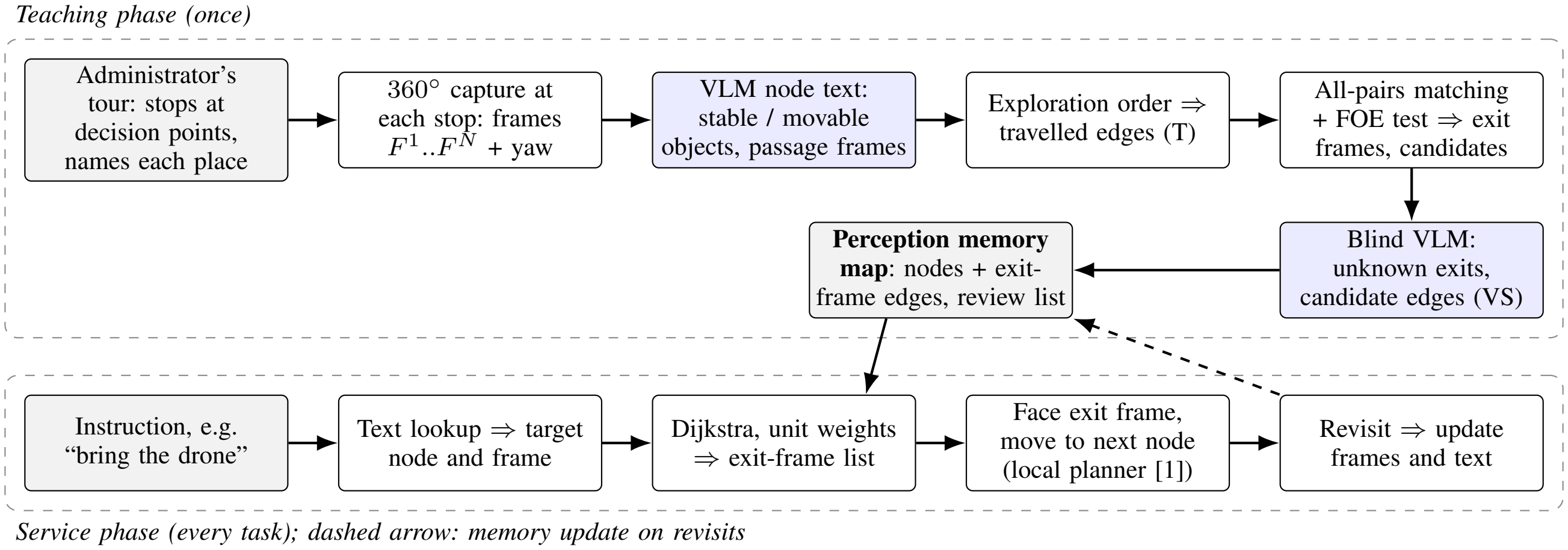
\begin{figure*}[t]
\centering
\begin{tikzpicture}[
  font=\footnotesize, >=Latex,
  box/.style={draw, rounded corners=2pt, align=center, minimum height=1.05cm, text width=2.75cm, inner sep=2pt, fill=white},
  dat/.style={box, fill=black!5},
  vlm/.style={box, fill=blue!8},
  arr/.style={->, thick}]
\def\dx{3.45}
\node[dat] (tour) at (0,0)      {Administrator's tour: stops at decision points, names each place};
\node[box] (cap)  at (\dx,0)    {$360^\circ$ capture at each stop: frames $F^1..F^N$ + yaw};
\node[vlm] (txt)  at (2*\dx,0)  {VLM node text: stable / movable objects, passage frames};
\node[box] (ord)  at (3*\dx,0)  {Exploration order $\Rightarrow$ travelled edges (T)};
\node[box] (foe)  at (4*\dx,0)  {All-pairs matching + FOE test $\Rightarrow$ exit frames, candidates};
\node[vlm] (blind) at (4*\dx,-1.65) {Blind VLM: unknown exits, candidate edges (VS)};
\node[dat] (map)  at (2.5*\dx,-1.65) {\textbf{Perception memory map}: nodes + exit-frame edges, review list};
\node[dat] (ins)  at (0,-3.55)      {Instruction, e.g.\ ``bring the drone''};
\node[box] (look) at (\dx,-3.55)    {Text lookup $\Rightarrow$ target node and frame};
\node[box] (dij)  at (2*\dx,-3.55)  {Dijkstra, unit weights $\Rightarrow$ exit-frame list};
\node[box] (exe)  at (3*\dx,-3.55)  {Face exit frame, move to next node (local planner~\cite{kumar2026multitask})};
\node[box] (upd)  at (4*\dx,-3.55)  {Revisit $\Rightarrow$ update frames and text};
\draw[arr] (tour)--(cap); \draw[arr] (cap)--(txt); \draw[arr] (txt)--(ord); \draw[arr] (ord)--(foe);
\draw[arr] (foe)--(blind); \draw[arr] (blind)--(map);
\draw[arr] (ins)--(look); \draw[arr] (look)--(dij); \draw[arr] (dij)--(exe); \draw[arr] (exe)--(upd);
\draw[arr] (map.south) ++(-0.6,0) -- ($(dij.north)+(0.9,0)$);
\draw[arr, dashed] (upd.north west) -- (map.south east);
\begin{scope}[on background layer]
\node[draw=black!45, dashed, rounded corners, fit=(tour)(foe)(blind)(map), inner sep=6pt] (teach) {};
\node[draw=black!45, dashed, rounded corners, fit=(ins)(upd), inner sep=6pt] (serve) {};
\end{scope}
\node[font=\footnotesize\itshape, anchor=south west] at (teach.north west) {Teaching phase (once)};
\node[font=\footnotesize\itshape, anchor=north west] at (serve.south west) {Service phase (every task); dashed arrow: memory update on revisits};
\end{tikzpicture}
\caption{Overview. In the teaching phase the administrator takes the robot through the building once; the robot captures a $360^\circ$ frame set at each decision point, a VLM writes the node's text memory, and the edges and exit frames are derived from the exploration order, from image geometry and, for undecided cases, from a blind VLM protocol. In the service phase an instruction is grounded by text lookup and turned into a list of exit frames by Dijkstra's algorithm. Blue boxes use a VLM. Execution is evaluated in simulation (Section~\ref{sec:sim}) and on the real robot (Section~\ref{sec:realloop}); the memory update is not evaluated in this paper.}
\label{fig:overview}
\end{figure*}

\subsection{Definition}
\label{sec:def}
The perception memory map is a directed graph $\mathcal{G}=(\mathcal{V},\mathcal{E})$. Node $v\in\mathcal{V}$ is a decision point of the environment: a door, a junction of corridors, a lift lobby, the foot of a staircase or the centre of a room with several exits. It holds
\begin{equation}
v = \big(\{F_v^k\}_{k=1}^{N_v},\ T_v,\ \ell_v,\ t_v\big),\qquad F_v^k=(I_v^k,\ \psi_v^k),
\label{eq:node}
\end{equation}
where $I_v^k$ is the $k$-th image of a $360^\circ$ sweep, $\psi_v^k$ its yaw relative to the robot heading at capture ($\psi_v^1=0$), $T_v$ the node text file, $\ell_v$ the place name given by the administrator, and $t_v$ the capture time. When an RGB-D camera is used, $I_v^k$ includes the aligned depth image.

The text file $T_v$ is written by a VLM from the frames of $v$. It lists \emph{stable} objects (doors, signboards, machines, fixed furniture), \emph{movable} objects, and \emph{passages}, i.e.\ frames that look into a doorway, corridor, walkway, ramp, staircase or lift with free floor ahead; each entry names the frame in which it is seen. We denote the passage frames of $v$ by $\mathcal{P}_v\subseteq\{1,\dots,N_v\}$.

\begin{definition}[Exit frame]
For a directed edge $(u,v)\in\mathcal{E}$, the exit frame $x_{uv}\in\{1,\dots,N_u\}$ is the frame of $u$ whose viewing direction is closest to the direction in which the robot leaves $u$ to reach $v$.
\end{definition}

\begin{figure*}[t]
\centering
\includegraphics[width=\linewidth]{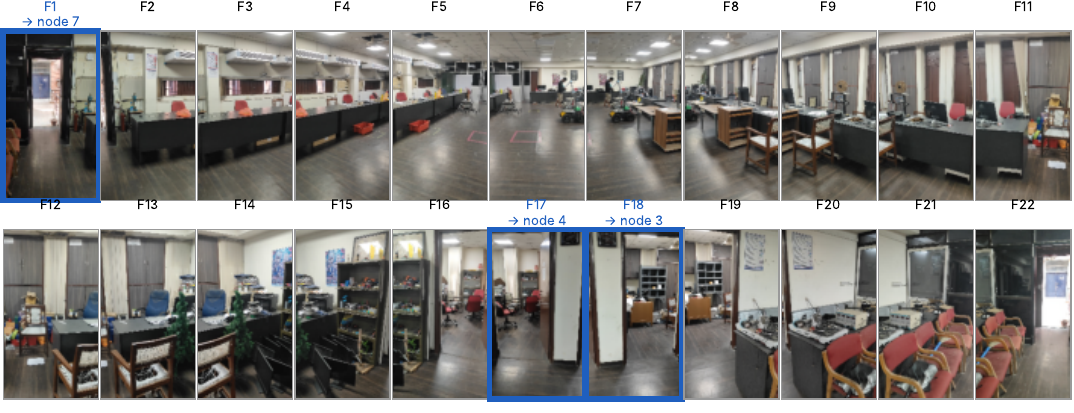}
\caption{Node 1 (a laboratory) of Scenario~1: 22 frames of the $360^\circ$ sweep ($\Delta\theta=16.4^\circ$). The node text file lists F1 and F17 as passage frames. Blue: exit frames found by the method, toward node 7 (F1, through the lab door), node 4 (F17) and node 3 (F18). F18 is not listed as a passage in the text file; it was accepted through the inferred-direction fallback of Section~\ref{sec:exitsel} and flagged with low confidence.}
\label{fig:node1}
\end{figure*}

Each connected pair has two directed edges with, in general, different exit frames. The exit frame replaces the metric displacement of a conventional graph: it does not say how far $v$ is, but what the robot should see when it sets off toward it (Fig.~\ref{fig:node1}).

\subsection{Number of Frames and Capture}
\label{sec:capture}
The frames must cover the full circle with overlap, so that every object appears near the centre of at least one frame. For a camera with horizontal field of view $\Phi$ and required overlap $\rho$ between neighbouring frames,
\begin{equation}
N=\left\lceil\frac{360^\circ}{\Phi\,(1-\rho)}\right\rceil,\qquad \Delta\theta=\frac{360^\circ}{N},
\label{eq:nframes}
\end{equation}
which guarantees an overlap $1-\Delta\theta/\Phi\ge\rho$; with $\rho=0.5$ a RealSense D455 ($\Phi\approx 90^\circ$) needs $N=8$ frames. The frames are indexed by yaw, $k=(\mathrm{round}(\psi/\Delta\theta)\bmod N)+1$, so that frame $k$ always points in the same direction relative to the robot. Without a pan unit, Eq.~(\ref{eq:nframes}) gives the target yaws and the actual yaws are measured from the images (Section~\ref{sec:experiments}).

\subsection{Tour Capture Rule}
\label{sec:tourrule}
The memory can contain only the edges that the tour data can show, and every source of edge evidence (feature matches, the FOE test, free space in depth, the VLM) needs the two places to see each other. The administrator therefore follows one rule when choosing where the robot stops.

\begin{definition}[Visibility rule]
Every node must be \emph{directly visible} from at least one node of each neighbouring region: the straight segment between the capture positions $p_u$ and $p_v$ is free of obstacles for the robot and not longer than the depth range $D$,
\begin{equation}
\mathrm{vis}(u,v)\ \Leftrightarrow\ \|p_u-p_v\|\le D\ \wedge\ \overline{p_u p_v}\cap\mathcal{O}=\emptyset,
\label{eq:vis}
\end{equation}
where $\mathcal{O}$ is the set of obstacles (walls, closed doors, glass, fixed furniture).
\end{definition}

In practice the rule asks for a node at every gate (door, passage opening) in addition to the decision points, so that the views of neighbouring nodes share the gate and the segment between them passes through it. A place without a directly visible neighbour can be connected only by a walk recorded between the two places. Section~\ref{sec:sim} shows how strongly the recall depends on this rule.

\subsection{Memory Update}
\label{sec:update}
When the robot returns to a node, the stored frame that shows the same view is replaced and the text file is updated, so that movable objects stay current; the edges are kept. This rule bounds the memory; its long-term behaviour is not evaluated here.

\section{CONSTRUCTION OF THE MAP}
\label{sec:construction}
\subsection{Travelled Edges from the Exploration Order}
The tour produces captures $c_1,\dots,c_M$ in time order, each assigned to a node $\nu(c_m)$ (a revisit is assigned to the existing node, here by the administrator's place name). The path between consecutive captures of different nodes was walked directly:
\begin{equation}
\begin{aligned}
&\nu(c_m)\neq\nu(c_{m+1})\ \Rightarrow\\
&\quad(\nu(c_m),\nu(c_{m+1})),\ (\nu(c_{m+1}),\nu(c_m))\in\mathcal{E}_T .
\end{aligned}
\label{eq:travelled}
\end{equation}
Both directions are added, because a walked passage can be walked back, and revisits give branching structures: the order $1,3,1,4$ gives $1$--$3$ and $1$--$4$ but not $3$--$4$. A travelled edge needs no image evidence and is immune to plain walls, glass, poor light and repeated structures; what the order does not give is the exit frame.

\subsection{Focus-of-Expansion Test}
\label{sec:foe}
\begin{figure}[t]
\centering
\includegraphics[width=\linewidth]{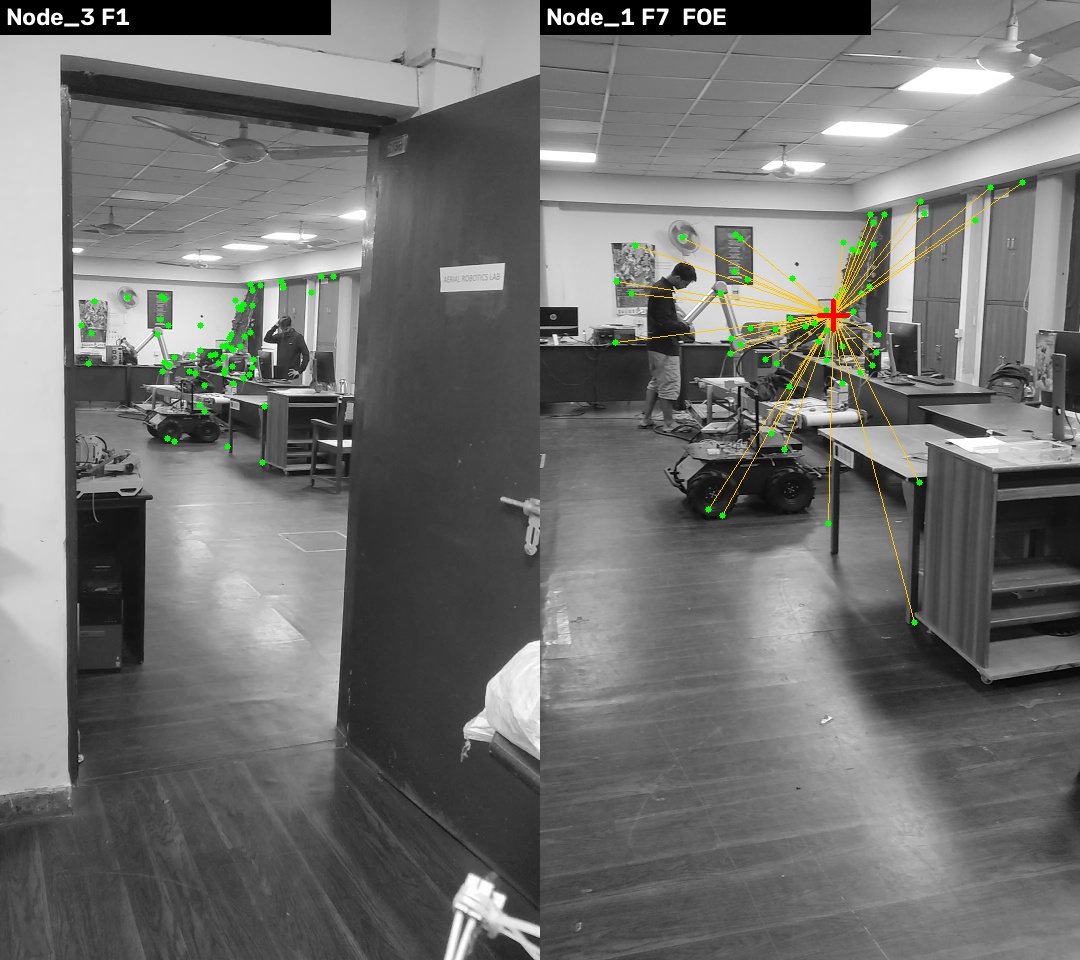}
\caption{FOE test between frame F1 of node 3 (a laboratory, looking through its door) and frame F7 of node 1 (another laboratory), Scenario~1. Matched points (green) of node 1 lie on lines (yellow) through one point, the FOE (red cross), and move away from it: node 1 lies ahead of node 3 in the direction of F1, and F1 is the exit frame of node 3 toward node 1.}
\label{fig:foe}
\end{figure}

Let frame $a$ of node $u$ and frame $b$ of node $v$ have matched feature points $\mathbf{p}_i\leftrightarrow\mathbf{q}_i$, $i=1,\dots,n$ (SIFT~\cite{lowe2004sift}, mutual nearest neighbours with Lowe's ratio test). If camera $b$ stands ahead of camera $a$, i.e.\ $v$ lies in the direction that frame $a$ is looking, then, after the rotation $R$ between the two cameras is removed, the image of every static point moves along a line through one point $\mathbf{e}$, the focus of expansion, and away from it~\cite{longuet1980interpretation}:
\begin{equation}
\mathbf{q}_i-\mathbf{e}=\lambda_i\,(\mathbf{p}'_i-\mathbf{e}),\qquad \lambda_i=\frac{Z_i}{Z_i-d_i}>1,
\label{eq:foe}
\end{equation}
where $\mathbf{p}'_i=\pi(KRK^{-1}\tilde{\mathbf{p}}_i)$ is the de-rotated point, $K$ the camera matrix, $Z_i$ the depth of the point in camera $a$ and $d_i>0$ the forward component of the displacement. In words, the matched points of the farther view are the points of the nearer view, scaled about $\mathbf{e}$: their relative positions are preserved and only their distances from $\mathbf{e}$ grow. The test checks exactly this.
\begin{enumerate}
\item \emph{De-rotation.} The frames of two nodes are not aligned, so $R$ is searched over yaw $\in[-20^\circ,20^\circ]$ (step $2.5^\circ$) and pitch $\in[-4^\circ,4^\circ]$ (step $4^\circ$), then refined around the best value (steps $0.5^\circ$ and $1^\circ$).
\item \emph{Radial concurrency.} For each $R$, every match defines the line through $\mathbf{p}'_i$ and $\mathbf{q}_i$. Two random lines give a hypothesis for $\mathbf{e}$ (RANSAC~\cite{fischler1981ransac}, 200 hypotheses); a match is an inlier if its line passes within $0.012\max(W,H)$ pixels of $\mathbf{e}$, $\mathbf{q}_i-\mathbf{e}$ points the same way as $\mathbf{p}'_i-\mathbf{e}$, and $\lambda_i>0.98$. The best hypothesis is refined by least squares on the inliers.
\item \emph{Expansion.} The median of $\lambda_i$ over the inliers must be at least $1.03$, i.e.\ camera $b$ is ahead of camera $a$ and not behind it.
\item \emph{Angular coverage.} The directions of the inliers around $\mathbf{e}$, in 12 bins of $30^\circ$, must cover at least $90^\circ$. This rejects matches that all lie on one side, such as a pure sideways shift.
\item \emph{Neighbourhood preservation.} For each inlier, at least one third of its six nearest neighbours in frame $a$ must remain among its six nearest neighbours in frame $b$; inliers that break this are removed. The mean preserved fraction is the \emph{locality} $\eta\in[0,1]$.
\end{enumerate}
The test passes if at least eight inliers remain and conditions 3 and 4 hold. Its output is a record $r=(a,b,n_r,\eta_r,\beta_{ab},\beta_{ba})$ with the inlier count $n_r$, the locality, the bearing $\beta_{ab}$ of $v$ seen from frame $a$, obtained from the ray $\mathbf{m}=K^{-1}\tilde{\mathbf{e}}$ rotated into frame $a$, and the bearing $\beta_{ba}$ of $u$ seen from frame $b$, obtained from $-\mathbf{m}$. Records with $|\beta_{ab}|>\Phi/2+5^\circ$ are discarded, since $v$ must lie inside the field of view of the frame that looks toward it. The score of a record is $s(r)=n_r\,\eta_r$. Fig.~\ref{fig:foe} shows a record found between nodes 3 and 1.

Every frame of every node is tested against every frame of every other node, in both directions, when they share at least ten matches; the best eight records per ordered node pair are kept, so that the decisions below can be revised without repeating the matching.

\subsection{Exit-Frame Selection}
\label{sec:exitsel}
Let $\mathcal{R}_{u\to v}$ be the records in which a frame of $u$ looks toward $v$, and $\mathcal{R}_{v\to u}$ those in which a frame of $v$ looks toward $u$. Let $\sigma_u=\pm1$ be the turning direction of the sweep of $u$, $d(\alpha,\beta)=|\wrap(\alpha-\beta)|$ the angular distance, and $\mathcal{N}(\phi,\tau;S)$ the frames of $S$ whose yaw lies within $\tau$ of $\phi$, ordered by distance.

\emph{Observed direction.} The best record $r\in\mathcal{R}_{u\to v}$ (by score) gives the direction of $v$ in the yaw frame of $u$, and the exit frame is the nearest passage frame within $1.5\Delta\theta$, or the looking frame itself if there is none:
\begin{equation}
\phi^{\mathrm{obs}}_{uv}=\wrap\!\big(\psi_u^{a}+\sigma_u\beta_{ab}\big),\quad x_{uv}=\mathcal{N}(\phi^{\mathrm{obs}}_{uv},1.5\Delta\theta;\mathcal{P}_u)_1 .
\label{eq:obs}
\end{equation}

\emph{Inferred direction.} The best record $r'\in\mathcal{R}_{v\to u}$, in which frame $b$ of $u$ is seen ahead, gives the direction from which $v$ looked at $u$; the exit of $u$ toward $v$ points back along it:
\begin{equation}
\phi^{\mathrm{inf}}_{uv}=\wrap\!\big(\psi_u^{b}+\sigma_u\beta_{ba}\big),\quad x_{uv}=\mathcal{N}(\phi^{\mathrm{inf}}_{uv},\Delta\theta;\mathcal{P}_u)_1 .
\label{eq:inf}
\end{equation}
If no passage frame lies within $\Delta\theta$ but the record has at least 40 inliers, the nearest frame of any kind is accepted and flagged; this is how F18 of node 1 in Fig.~\ref{fig:node1} was found.

\emph{Passage prior.} Records whose looking frame is a passage frame are used first. Records from other frames, e.g.\ along a corridor with repeated pillars, show that the nodes are related but are used for the exit only if no passage record exists, and the exit is then flagged.

\emph{Direction consistency.} If both $r$ and $r'$ exist, the two directions they imply must be roughly opposite at both nodes:
\begin{equation}
\begin{aligned}
d\big(\psi_v^{b(r)},\,\psi_v^{a(r')}+180^\circ\big)&\le 90^\circ\quad\text{and}\\
d\big(\psi_u^{a(r)},\,\psi_u^{b(r')}+180^\circ\big)&\le 90^\circ .
\end{aligned}
\label{eq:cons}
\end{equation}
Otherwise the record with the lower score is dropped. This rule removes matches between two different but similar-looking places.

\emph{Decision and confidence.} The observed exit is preferred; the inferred exit is kept as an alternative. Confidence is \emph{high} for $n_r\ge40$ and $\eta_r\ge0.6$, \emph{medium} for $n_r\ge20$, and \emph{low} otherwise or when only the inferred direction is available; it is raised by one level when the observed and inferred exits agree. If no exit is found and the node has exactly one passage frame, that frame is used with medium confidence. Exits that remain undecided are marked ``?''.

\subsection{Untravelled Edges}
Pairs of nodes that were not walked directly may still be connected. Such a pair is accepted as a geometric edge only with strong evidence: records with at least 30 inliers and locality at least $0.6$ in both directions (or one such record and any record in the other direction), and exits at both ends that are not used by another edge; an optional logistic-regression veto over simple pair cues changed nothing here (Table~\ref{tab:ablation}, C6). All other pairs with evidence become \emph{candidates} for the next step.

\subsection{Blind VLM Adjudication}
\label{sec:blind}
Two kinds of questions are passed to a VLM: travelled edges whose exit is ``?'', and candidate pairs (one question per direction). A question shows the passage frames of node $A$, labelled \texttt{A-1}, \texttt{A-2}, \dots, and five or six frames around node $B$ with the object names of $B$; the model must answer in JSON whether $B$ is reached directly through one of the A images, giving the image or ``none'', the visual evidence seen in both places, and a confidence. The protocol guards against three biases:
\begin{itemize}
\item \emph{Prior knowledge:} place names and node identities are never shown; only images and object names are.
\item \emph{Position and label bias}~\cite{zheng2024selection}: the images are renumbered and shuffled independently in every trial, so a preference for, e.g., \texttt{A-1} cannot repeat consistently.
\item \emph{Forced choice:} ``none'' is always allowed and the prompt states that ``none'' is correct whenever the model is not sure; an answer must name concrete shared evidence (the same sign, object or continuing corridor).
\end{itemize}
Every question is asked in independent trials (two in Scenario~1, three in Scenarios~2 and~3), each by a fresh model instance. An exit is accepted if the trials agree on the same frame with confidence at least $0.4$; a candidate edge is accepted (source VS) only if both directions are accepted and neither exit is used by another edge.

\subsection{Output and Review}
The map is a text file with one directed edge per line (\texttt{from | to | exit | source | confidence | alternative}; source T, V, VS or M for manual). A review list collects unknown, low-confidence and doubly used exits; manual corrections are kept in a separate file and applied last, so the automatic result stays reproducible.


\section{USING THE MEMORY FOR TASKS}
\label{sec:service}
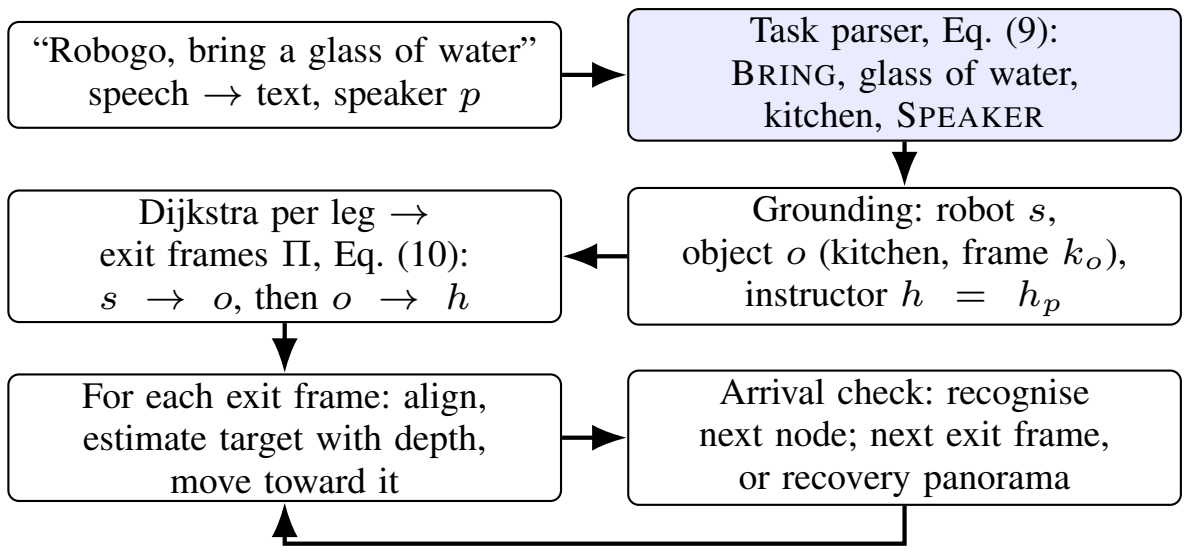
\begin{figure}[t]
\centering
\begin{tikzpicture}[font=\scriptsize, >=Latex,
  b/.style={draw, rounded corners=2pt, align=center, text width=3.55cm, minimum height=0.7cm, inner sep=1.5pt, fill=white},
  v/.style={b, fill=blue!8}, a/.style={->, thick}]
\node[b]  (s1) at (0,0)      {``Robogo, bring a glass of water''\\ speech $\rightarrow$ text, speaker $p$};
\node[v]  (s2) at (4.1,0)    {Task parser, Eq.~(\ref{eq:task}):\\ \textsc{Bring}, glass of water,\\ kitchen, \textsc{Speaker}};
\node[b]  (s3) at (4.1,-1.2){Grounding: robot $s$,\\ object $o$ (kitchen, frame $k_o$),\\ instructor $h=h_p$};
\node[b]  (s4) at (0,-1.2)  {Dijkstra per leg $\rightarrow$\\ exit frames $\Pi$, Eq.~(\ref{eq:plan}):\\ $s\to o$, then $o\to h$};
\node[b]  (s5) at (0,-2.4)  {For each exit frame: align,\\ estimate target with depth,\\ move toward it};
\node[b]  (s6) at (4.1,-2.4){Arrival check: recognise\\ next node; next exit frame,\\ or recovery panorama};
\draw[a] (s1)--(s2); \draw[a] (s2)--(s3); \draw[a] (s3)--(s4); \draw[a] (s4)--(s5);
\draw[a] (s5)--(s6); \draw[a] (s6.south) -- ++(0,-0.25) -| (s5.south);
\end{tikzpicture}
\caption{From a spoken request to motion. Blue: VLM. The memory is used for grounding,
planning and the arrival check; depth is used only inside a leg.}
\label{fig:task}
\end{figure}

The memory is built so that a short request is enough for the robot to act. This section describes how a request such as \emph{``Robogo, bring a glass of water''} is turned into a sequence of exit frames and executed with the live RGB-D view, without a metric map; Fig.~\ref{fig:task} summarises the procedure.

\subsection{Task Instruction}
\label{sec:task}
A registered user addresses the robot by its name, by speech or on the web dashboard. The transcript $q$ is passed, with the place names $\{\ell_v\}$ and the identity of the speaker, to a VLM used as a task parser, which returns
\begin{equation}
\tau=\big(a,\ o,\ \hat{o}_{\mathrm{src}},\ d\big),
\label{eq:task}
\end{equation}
where $a$ is the action (\textsc{GoTo}, \textsc{Find}, \textsc{Bring} or \textsc{Take}), $o$ the object, $\hat{o}_{\mathrm{src}}$ an optional place where it is expected, and $d$ the destination (the speaker for \textsc{Bring}, unless another is named). The parser answers in JSON, leaves a field empty rather than guessing, and never sees the graph, so a wrong parse can be detected against the memory before the robot moves.

\subsection{Grounding the Three Locations}
\label{sec:who}
Three locations are grounded in the memory. The robot's node $s$ is the node it last reached, or is found by localising the current view (Section~\ref{sec:localisation}), which also gives its heading. The object is matched against the object lists of all node text files, giving pairs $(v,k)$ of node and frame; if no node lists it, the parser ranks the nodes whose objects suggest it (for a glass: kitchen counter, sink, refrigerator), and the hint $\hat{o}_{\mathrm{src}}$ of Eq.~(\ref{eq:task}) is placed first. The instructor's node $h$ is the place named in the request, else the node where the user was last seen, else the user's usual place; otherwise the robot asks back. Details of the object search and the user records are given in Section~S2 of the supplementary material.

\subsection{Task Plan as a Sequence of Exit Frames}
\label{sec:plan}
A \textsc{GoTo} or \textsc{Find} task has one leg, $s\to g$; a \textsc{Bring} task has two, $s\to o$ and $o\to h$. Each leg is planned on $\mathcal{G}$ with Dijkstra's algorithm.

\begin{proposition}
With unit edge weights, Dijkstra's algorithm on $\mathcal{G}$ returns a route
$s=v_0,v_1,\dots,v_m=g$ with the minimum number of node-to-node transitions $m$, in
$O(|\mathcal{E}|+|\mathcal{V}|\log|\mathcal{V}|)$ time. The executable plan of the leg
is the exit-frame sequence $(x_{v_0v_1},x_{v_1v_2},\dots,x_{v_{m-1}v_m})$ followed by
the frame of $g$ that shows the target.
\end{proposition}

Unit weights are used because the map stores no distances; minimising the number of transitions also minimises the decision points at which an exit frame must be recognised. If several nodes $o$ contain the object, the one with the shortest whole task, $\min_o(|P(s,o)|+|P(o,h)|)$, is chosen, and the plan is
\begin{equation}
\Pi=\big(x_{v_0v_1},\dots,x_{v_{m-1}o},\ k_o\ \big\|\ x_{ov'_1},\dots,x_{v'_{n-1}h},\ k_h\big),
\label{eq:plan}
\end{equation}
where $k_o$ and $k_h$ are the frames that show the object and the instructor's place. On the memory of Scenario~1, a route query takes about 0.03\,ms. Three example queries, one of which passes a wrong exit, are listed in Table~S6 of the supplementary material.

\subsection{Executing an Exit Frame with the Live View}
\label{sec:exec}
\begin{figure}[t]
\centering
\includegraphics[width=\columnwidth]{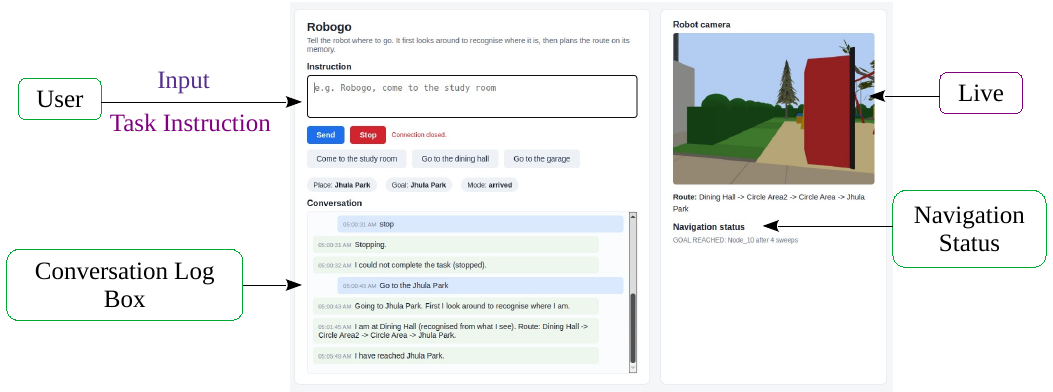}
\caption{Robot--user dashboard. The user types ``Go to the Jhula Park''; the robot recognises its start from its own sweep (``I am at Dining Hall''), reports the route and finally ``I have reached Jhula Park''. Right: live view, planned route and status. The start is never entered by the user.}
\label{fig:dashboard}
\end{figure}

\begin{figure*}[t]
\centering
\includegraphics[width=\textwidth]{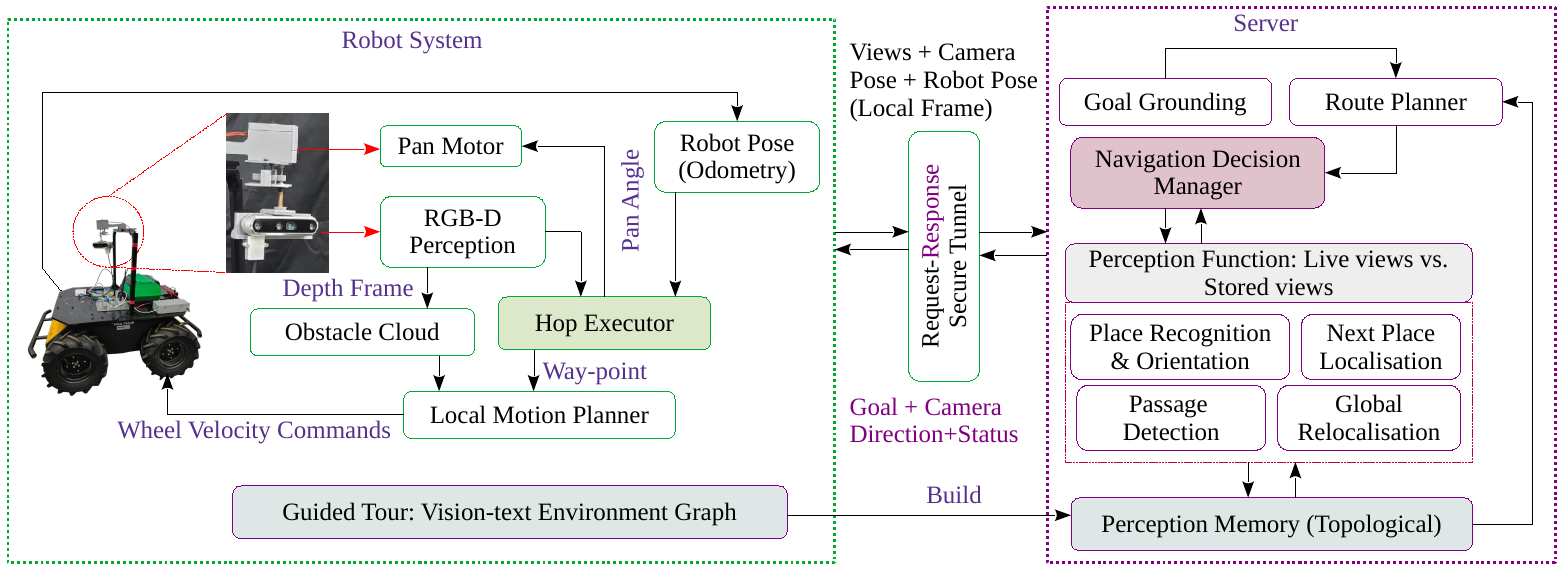}
\caption{Robot--server system for executing a task plan on the perception memory. The guided tour builds the memory once (bottom right): nodes are $360^\circ$ RGB-D frame sets with their text, directed edges store the exit frame, and no coordinates are stored. The server grounds the goal and plans the exit frames $\Pi$ (top); each step $u\rightarrow v$ is one \emph{hop}, executed by the hop executor on the robot with the perception functions of the server (Section~\ref{sec:exec}).}
\label{fig:navsys}
\end{figure*}

Fig.~\ref{fig:navsys} shows how a plan is executed by the robot together with a
server that holds the memory and does the image processing. A hop is executed as follows.
(1)~The hop executor stops the robot, takes the current odometry pose as the origin of a
local frame ($x$: heading, $y$: left) and records a $360^\circ$ sweep with the camera on the
pan motor. (2)~The views, with camera and robot pose in the local frame, are sent over a
secure request--response link. (3)~\emph{Place recognition and orientation} matches the
sweep with the stored frames of $u$ and its neighbours (\emph{global relocalisation}
searches the whole memory if none is recognised) and votes for the heading offset between the
sweep and the stored frames, which turns the exit frame into a direction in the local
frame. (4)~The goal is the position of $v$ when a live view is registered with a stored
view of $v$ using depth (\emph{next-place localisation}); otherwise it is the centre of a
door found in the depth image, or a point on the free way toward the exit (\emph{passage
detection}). (5)~While driving, one view every $1.5$\,s refines the goal; the navigation
decision manager returns it with the camera direction and a status, and the hop executor
turns it into a waypoint for the local motion planner, which avoids obstacles using the
obstacle cloud from depth. (6)~When the view of $v$ places the robot within $0.7$\,m of $v$
(or after a door is passed without seeing $v$), the robot stops, sweeps again, and the sweep
confirms $v$ and gives the exit of the next hop. Odometry is used only from one stop to the
next and is reset at every node, so no global map is built and drift does not accumulate
along the route. The user gives instructions and follows the replies, the planned route and the status on the web dashboard of Fig.~\ref{fig:dashboard}.

\emph{Recovery.} If the next place is not recognised after a fixed number of attempts, or no exit frame can be found, the robot stops, records a panorama and asks the administrator for help on the dashboard. A variant that executes an exit frame from a single aligned view (heading alignment, depth target and stop distance) and its algorithm are given in Section~S1 of the supplementary material.

\emph{Why depth and not a metric map.} The only metric quantity used is the range to
what the robot currently sees, measured when it acts on it; the memory supplies the
direction (the exit frame) and the confirmation (the arrival check), so no map has to be
built, maintained or corrected for drift.

\subsection{Image-Based Localisation in the Memory}
\label{sec:localisation}
An instruction may refer to a place by an image (``bring it here''), and the robot must find out where it stands from its current view. To avoid matching the query against every stored frame, each node keeps a \emph{feature grid} computed once when the map is built,
\begin{equation}
\mathcal{F}_v^k=\big(\{(\mathbf{x}_i,\mathbf{d}_i)\},\ \mathbf{g}_v^k,\ \psi_v^k\big),
\label{eq:grid}
\end{equation}
where $\{(\mathbf{x}_i,\mathbf{d}_i)\}$ are up to 1500 SIFT keypoints~\cite{lowe2004sift} with
RootSIFT descriptors, $\mathbf{g}_v^k$ is a global descriptor of the whole frame and $\psi_v^k$ is its yaw.

\emph{Global descriptor.} A vocabulary $\{\mathbf{c}_j\}_{j=1}^{K}$ of $K=64$ visual words is
learned by $k$-means from the descriptors of the map itself. Each frame is summarised by the
VLAD vector~\cite{jegou2010vlad} of its descriptors,
\begin{equation}
\mathbf{V}_j=\sum_{i:\,\mathrm{NN}(\mathbf{d}_i)=j}(\mathbf{d}_i-\mathbf{c}_j),\qquad j=1,\dots,K,
\label{eq:vlad}
\end{equation}
followed by signed square-root, per-word and global $\ell_2$ normalisation, which gives an
$8192$-dimensional unit vector $\mathbf{v}$. A small appearance vector $\mathbf{h}$ (an HSV colour
histogram and a $4\times4$ grid of gradient-orientation histograms, 320 values, unit norm) is
added, and the similarity between a query $q$ and a stored frame is
\begin{equation}
s(q,F_v^k)=\mathbf{v}_q^{\top}\mathbf{v}_v^k+w\,\mathbf{h}_q^{\top}\mathbf{h}_v^k,\qquad w=0.3 .
\label{eq:gsim}
\end{equation}

\emph{Coarse-to-fine query.} The similarity of Eq.~(\ref{eq:gsim}) to all stored frames is one matrix--vector product; the $k$ most similar frames are verified by ratio-test matching and a RANSAC fundamental matrix~\cite{fischler1981ransac}. The frame with the most inliers gives the node and, through $\psi_v^k$, the heading, so the first exit can be reached by a turn of $\wrap(\psi_u^{x_{uv}}-\psi_u^{k})$. If the robot knows the node it has just left, the search is restricted to that node and its neighbours.

\section{EXPERIMENTS}
\label{sec:experiments}
We validated the perception memory in three test scenarios that differ in sensor, platform and source of ground truth (Table~\ref{tab:scenarios}). \emph{Scenario~1} applies the construction to real smartphone images of a building with ground truth marked on site, and isolates every design choice in an ablation. \emph{Scenario~2} runs the complete system on a simulated RGB-D robot, with ground truth from the world model and end-to-end execution of typed instructions. \emph{Scenario~3} builds the memory on a real robot, a Clearpath Husky A200 with an Intel RealSense D435i, without odometry. Table~\ref{tab:results} collects the main results of all three, and Section~\ref{sec:realloop} evaluates the complete loop on the real robot in three further environments.

\begin{table*}[t]
\centering
\caption{The three test scenarios.}
\label{tab:scenarios}
\footnotesize
\renewcommand{\arraystretch}{1.1}
\setlength{\tabcolsep}{4pt}
\begin{tabular}{@{}p{2.55cm}p{4.55cm}p{4.75cm}p{4.55cm}@{}}
\toprule
 & \textbf{Scenario 1: building, smartphone} & \textbf{Scenario 2: simulated house, RGB-D robot} & \textbf{Scenario 3: building, real RGB-D robot}\\
\midrule
Environment & laboratories, classroom, corridors, junctions & furnished house with garden and park ($\approx30\times40$\,m) & laboratories, corridors, lift, stairs, outdoor walkway\\
Sensor & smartphone video, $1080\times1920$, $\Phi\approx32^\circ$ & simulated RealSense D455 on a pan unit, $640\times480$, $\Phi=86^\circ$ & RealSense D435i on a Clearpath Husky A200, $640\times480$, $\Phi=53.9^\circ$ (self-calibrated)\\
Places / frames & 12 / 279 (22--26 per place) & 27 / 216 (8 per place) & 15 / 204 (7--32 per place)\\
Frame directions & from the video (image shift) & pan joint & from the images (robot turns on the spot)\\
Odometry & none & within one drive & available, not used\\
Tour & one walk with revisits & eight drives & one continuous drive (43\,min)\\
Ground truth & on site: 17 pairs, 19 exit frames & world model: 42 pairs, 84 exit frames & tour order only (14 legs)\\
VLM (node text, judge) & Claude & Gemini~3.5 Flash-Lite & Gemini~3.5 Flash-Lite\\
Evaluated & construction, ablation, routes & construction, route queries, instruction to path, end-to-end navigation & construction without odometry, routes, recognition\\
\bottomrule
\end{tabular}
\end{table*}

\subsection{Metrics and Implementation}
\label{sec:metrics}

\emph{Metrics.} Edge precision and recall are computed over undirected place pairs (pairs of unknown status are not counted in precision). For exit frames we report coverage (decided / known), accuracy (correct / decided) and overall (correct / known), and with eight frames per place also exits within one frame ($\pm45^\circ$). Since the memory exists to plan routes, we run Dijkstra's algorithm for all ordered place pairs and count routes that are valid (every hop a true edge), shortest, correct (every exit given and right) or wrong (an exit contradicts the ground truth).

\emph{Implementation.} All scenarios use the same code and the FOE parameters of Section~\ref{sec:foe}, run on CPUs only; no manual edges are used in any reported result. Hardware, software and per-scenario settings are listed in Section~S3 of the supplementary material.

\subsection{Scenario 1: Building Recorded with a Smartphone}
\label{sec:data}

\emph{Data and ground truth.} We recorded 12 places of a multi-storey building (laboratories, a classroom, corridors, a stair and a lift junction) by turning a smartphone on the spot while recording video; 22--26 frames per place were extracted at the target yaws of Eq.~(\ref{eq:nframes}) with yaws measured from the images (details in Section~S3). The tour order was $1,3,1,4,2,5,6,7,8,9,10,11,12$. On site we established 17 connected pairs, the exit frames of 19 directed edges, and two pairs known not to be connected.

\begin{table*}[t]
\centering
\caption{Ablation of directed-edge construction in Scenario~1 (17 true node pairs, 19 directed edges with a known exit frame). Precision is computed over node pairs whose status is known. Coverage: exits decided / exits to decide; Accuracy: correct / decided; Overall: correct / exits to decide. Route columns: of the 132 ordered node pairs, the Dijkstra route on the predicted map is valid (every hop a true edge) and as short as the ground-truth route; \emph{Correct}: every exit frame on the route is given and equals the ground truth; \emph{Wrong}: at least one exit frame on the route contradicts the ground truth. No manual edges are used.}
\label{tab:ablation}
\footnotesize
\renewcommand{\arraystretch}{1.1}
\setlength{\tabcolsep}{3.2pt}
\begin{tabular}{llccccccccc}
\toprule
 & & \multicolumn{2}{c}{\textbf{Edges (node pairs)}} & \multicolumn{3}{c}{\textbf{Exit frames (directed)}} & \multicolumn{4}{c}{\textbf{Routes (132)}}\\
\cmidrule(lr){3-4}\cmidrule(lr){5-7}\cmidrule(lr){8-11}
 & \textbf{Configuration} & \textbf{Prec.} & \textbf{Recall} & \textbf{Cov.} & \textbf{Acc.} & \textbf{Overall} & \textbf{Valid} & \textbf{Short.} & \textbf{Correct} & \textbf{Wrong}\\
\midrule
\multicolumn{11}{l}{\textit{(a) Source of connectivity}}\\
A1 & Exploration order only (no images)            & 100 (11/11) & 64.7 & 0.0  & --   & 0.0  & 132 & 46 & 0 & 0 \\
A2 & Image geometry only (no exploration order)    & 100 (4/4)   & 23.5 & 42.1 & 75.0 & 31.6 & 10 & 10 & 8 & 2 \\
\midrule
\multicolumn{11}{l}{\textit{(b) Exit-frame estimator, exploration order fixed}}\\
B1 & Essential-matrix bearing, passage frames (no FOE)          & 100 (11/11) & 64.7 & 78.9 & 66.7 & 52.6 & 132 & 46 & 17 & 84 \\
B2 & FOE test without expansion/coverage checks & 100 (11/11) & 64.7 & 68.4 & 76.9 & 52.6 & 132 & 46 & 15 & 77 \\
B3 & FOE test, passage frames look (earlier) & 100 (11/11) & 64.7 & 57.9 & \textbf{100} & 57.9 & 132 & 46 & 18 & 0 \\
B4 & \textbf{FOE test, all-pairs evidence (proposed)} & 100 (11/11) & 64.7 & 57.9 & 90.9 & 52.6 & 132 & 46 & 14 & 35 \\
\midrule
\multicolumn{11}{l}{\textit{(c) Components removed from B4}}\\
C1 & -- passage-frame prior                         & 100 (11/11) & 64.7 & 73.7 & 57.1 & 42.1 & 132 & 46 & 10 & 99 \\
C2 & -- direction-consistency rule                  & 100 (11/11) & 64.7 & 63.2 & 91.7 & 57.9 & 132 & 46 & 18 & 35 \\
C3 & -- inferred (reverse) directions   & 100 (11/11) & 64.7 & 52.6 & 90.0 & 47.4 & 132 & 46 & 12 & 35 \\
C4 & -- non-passage fallback evidence               & 100 (11/11) & 64.7 & 47.4 & 88.9 & 42.1 & 132 & 46 & 12 & 35 \\
C5 & -- soft acceptance of non-passage exits        & 100 (11/11) & 64.7 & 52.6 & 90.0 & 47.4 & 132 & 46 & 12 & 35 \\
C6 & -- fused-cue veto                              & 100 (11/11) & 64.7 & 57.9 & 90.9 & 52.6 & 132 & 46 & 14 & 35 \\
\midrule
\multicolumn{11}{l}{\textit{(d) Blind VLM adjudication added to B4 (judge: Claude; anonymised, shuffled frames)}}\\
D1 & \textbf{2 trials agree, both dir., conf.\,$\ge$\,0.4 (prop.)} & \textbf{100 (12/12)} & 70.6 & \textbf{94.7} & \textbf{94.4} & \textbf{89.5} & 132 & 74 & 45 & 35 \\
D2 & 2 trials agree, conf.\,$\ge$\,0.6                & 100 (12/12) & 70.6 & 84.2 & 93.8 & 78.9 & 132 & 74 & 31 & 35 \\
D3 & Single trial (trial 1)                          & 100 (13/13)$^{\ast}$ & 76.5 & 100 & 94.7 & 94.7 & 107$^{\ast}$ & 83 & 48 & 25 \\
D4 & Single trial (trial 2)                          & 100 (13/13)$^{\ast}$ & 76.5 & 100 & 89.5 & 89.5 & 107$^{\ast}$ & 83 & 38 & 45 \\
D5 & 2 trials agree, one direction suffices        & 93.3 (14/15)$^{\ast}$ & 82.4 & 94.7 & 94.4 & 89.5 & 93$^{\ast}$ & 73 & 29 & 25 \\
\midrule
 & Ground truth as the map (reference)       & 100 & 100 & 100$^{\dagger}$ & 100 & 100 & 132 & 132 & 44$^{\dagger}$ & 0 \\
\bottomrule
\end{tabular}

\vspace{1mm}
\parbox{\textwidth}{\footnotesize
Values in \%, except route columns (number of the 132 routes).
$^{\ast}$D3--D5 add the node pair 6--8, whose status is not known (not counted in precision; routes through it are not counted as valid); D5 also adds the false edge 1--5.
$^{\dagger}$Exit frames are known for 19 of the 34 true directed edges, so only 44 of the ground-truth shortest routes can be verified exit by exit. A predicted map may take other (longer) routes whose exits are all known, so its count can exceed 44.}
\end{table*}

\emph{Ablation.} Table~\ref{tab:ablation} isolates each design decision. \emph{(a)~Connectivity:} the tour order alone finds 11 of the 17 pairs without error but no exit frame; image geometry alone finds only 4 pairs, because the views of two places overlap too rarely. The order tells \emph{whether} two places are connected, the images \emph{which way}. \emph{(b)~Exit estimator:} an essential-matrix bearing (B1) decides more exits (78.9\%) but only two thirds correctly; the FOE test reaches 76.9\% without its expansion and coverage checks (B2) and 90.9\% with them (B4); passage-only looking frames (B3) are exact (11/11) but leave only two untravelled candidates for the VLM, against ten for B4. \emph{(c)~Components:} without the passage prior (C1) accuracy drops to 57.1\% and 99 routes contain a wrong exit; removing the inferred directions, the non-passage fallback or the soft acceptance (C3--C5) loses one or two correct exits each, and removing the direction-consistency rule (C2) gains one exit here, as the false match it guards against does not occur in this dataset. \emph{(d)~VLM adjudication:} the blind protocol (D1) raises exit coverage from 57.9\% to 94.7\% and accuracy from 90.9\% to 94.4\%, adds the untravelled edge 1--7 with both exits correct, keeps the precision at 100\%, and raises the routes with all exits correct from 14 to 45; all seven checkable answers are correct. A single trial (D3, D4) decides every exit, but the two trials disagree on three questions (accuracy 94.7\% or 89.5\%); accepting a new edge with one confirmed direction (D5) admits the false edge 1--5, and a confidence threshold of 0.6 (D2) removes two correct exits and no wrong one.

\begin{table*}[t]
\centering
\caption{Perception memory in the three test scenarios. Sc.~2: value after the tour order, RGB and depth $\rightarrow$ value after the blind VLM. Sc.~3 has no ground truth beyond the tour order, so a pair joined outside the tour may still be a true neighbour. --: not applicable or no ground truth. Full results of each scenario are given in Tables~S1--S5 of the supplementary material.}
\label{tab:results}
\footnotesize
\renewcommand{\arraystretch}{1.06}
\setlength{\tabcolsep}{3pt}
\begin{tabular}{@{}p{1.45cm}p{4.35cm}>{\centering\arraybackslash}p{3.3cm}>{\centering\arraybackslash}p{4.0cm}>{\centering\arraybackslash}p{3.85cm}@{}}
\toprule
 & & \textbf{Sc. 1: building, smartphone} & \textbf{Sc. 2: simulated house, RGB-D robot} & \textbf{Sc. 3: building, real robot, no odometry}\\
\midrule
Data & Places / frames & 12 / 279 & 27 / 216 & 15 / 204\\
 & Object entries in the node text & 229 & 10--39 per place & 784\\
 & Place pairs tested / reference & 66 / 17 true pairs & 351 / 42 true pairs & 105 / 14 tour legs\\
\midrule
Edges & Precision (pairs with known status) & 100\% (12/12) & 100\% (19/19 $\rightarrow$ 27/27) & --\\
 & Recall & 70.6\% (12/17) & 45.2\% $\rightarrow$ 64.3\% (27/42) & --\\
 & Pairs joined by perception (of them tour legs) & -- & -- & FOE 2 (2); depth 7 (5)\\
 & Directed edges in the memory & 26 & 38 $\rightarrow$ 54 & 34\\
\midrule
Exit frames & Exact (of decided) & 94.4\% (17/18) & 81.6\% $\rightarrow$ 81.5\% (44/54) & --\\
 & Within one frame ($\pm45^\circ$) & -- & 94.7\% $\rightarrow$ 94.4\% (51/54) & --\\
 & Decided / to decide & 18/19 & 54/54 & 24/34 known\\
\midrule
Blind VLM & Questions $\times$ trials & 31 $\times$ 2 & 72 $\times$ 3 & 50 $\times$ 3\\
 & Consistent answers / correct & 8 / all 7 checkable & 17 / 15 (2 wrong, no edge made) & 2 exits filled; 3 of 12 confirmed, 2 contradicted\\
\midrule
Routes & Found / valid & 132 / 132 & 224 $\rightarrow$ 512 / all & 210 / --\\
 & As short as ground truth & 74 & 112 $\rightarrow$ 316 & --\\
 & All exits correct & 45 & 114 $\rightarrow$ 251 (exact), 166 $\rightarrow$ 434 ($\pm1$) & 70 with every exit known\\
\midrule
Recognition & Place from one view & -- & 70\% (image queries) & 88.2\% (180/204)\\
 & Start from an 8-frame sweep & -- & 15/17 tasks & --\\
\midrule
Frame dir. & Steps measured from the images & from the video & pan joint & 140/189\\
 & Steps wider than the capture rule / PnP vs.\ image yaw & -- & -- & 103/189 / $<1^\circ$\\
\midrule
Time & Evidence for all place pairs & 17.5\,min (2 cores) & 460\,s (8 processes) & 428\,s FOE + 361\,s PnP\\
 & Blind VLM & 62 requests & 47\,min & 1960\,s\\
 & Route query (Dijkstra) & 0.03\,ms & 3\,ms & 0.03\,ms\\
\bottomrule
\end{tabular}
\end{table*}

\begin{figure}[t]
\centering
\includegraphics[width=\columnwidth]{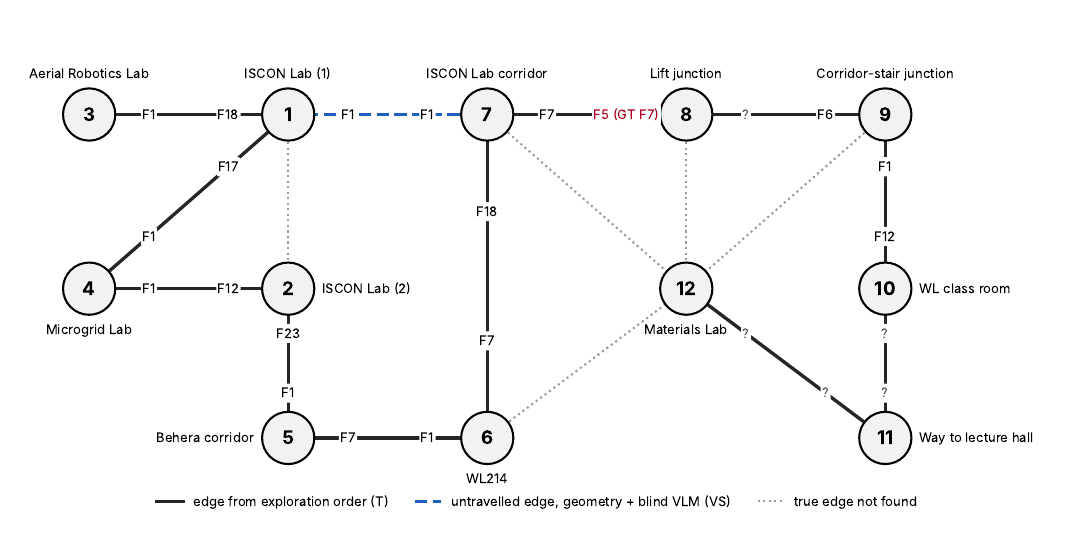}
\caption{Perception memory learned in Scenario~1 (schematic layout; positions are not metric). Each edge is labelled at each end with the exit frame of the node at that end. Red: the one wrong exit ($8\rightarrow7$, F5 instead of F7). ``?'': exit not decided. Dotted: true edges that were not found, all of them links of node 12 and the pair 1--2.}
\label{fig:map}
\end{figure}

\emph{Result and failures.} The final memory (Fig.~\ref{fig:map}, Table~\ref{tab:results}) has 100\% edge precision, 70.6\% recall and 17 of 18 decided exits correct, and all 132 routes are valid. The only wrong exit is $8\rightarrow7$ at the lift junction, where a door frame supported by 30 FOE inliers was preferred to the correct corridor frame, kept as the alternative; since this edge joins the two halves of the building it lies on 35 routes, which shows why route-level metrics and the review list matter. The missed links are those of node~12, which were not walked and have weak geometric evidence, and the pair 1--2, two positions in one large room that might better be one node.

\emph{Computation.} Matching and FOE testing of all 66 pairs is the only expensive step (17.5\,min on two cores, done once and cached; a repeated run gave an identical edge file); all edge decisions then take 36\,s.

\subsection{Scenario 2: Simulated House with an RGB-D Robot}
\label{sec:sim}

\begin{figure}[t]
\centering
\includegraphics[width=\columnwidth]{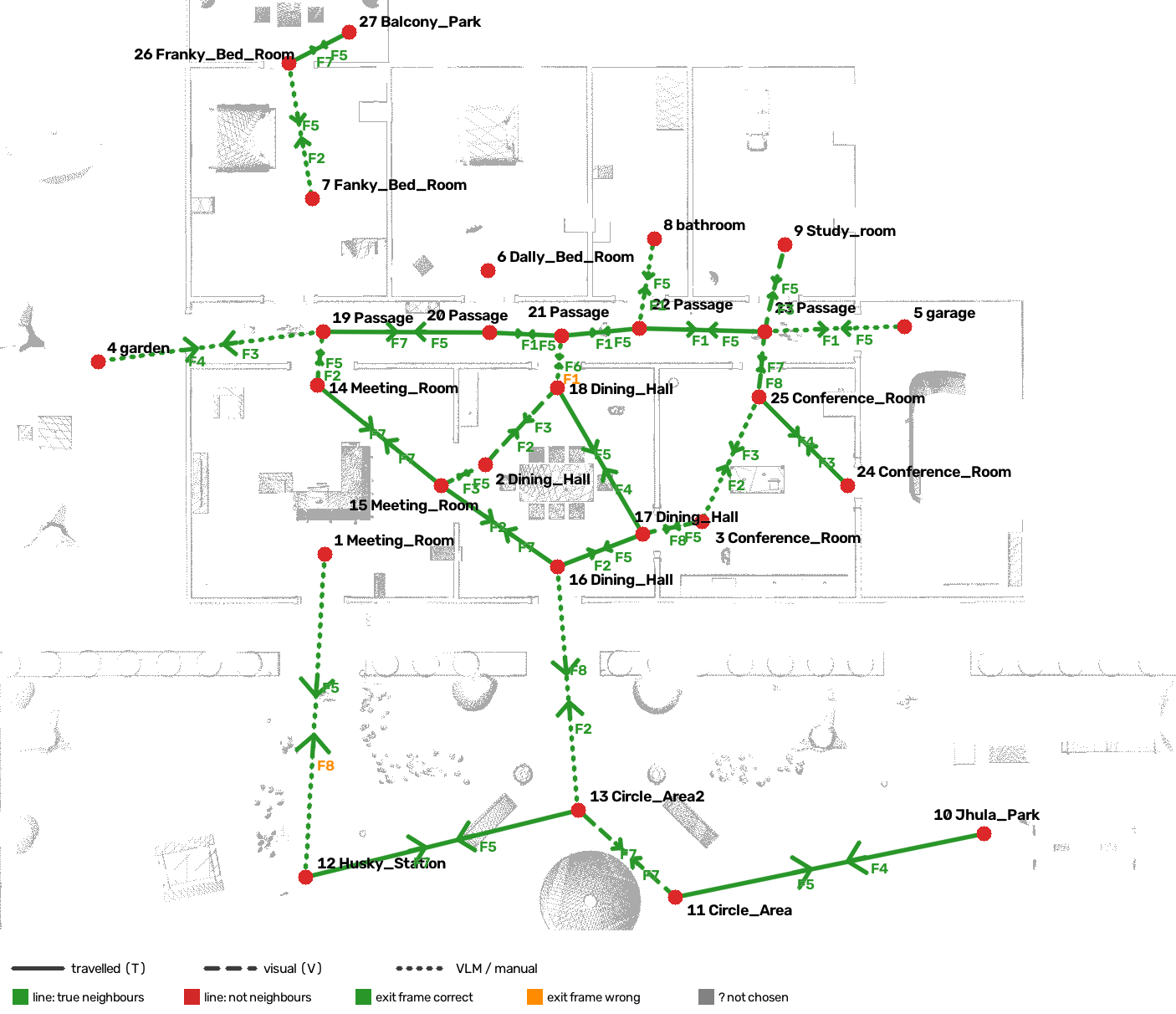}
\caption{Perception memory learned in Scenario~2 (27 places; a top view of the Gazebo world is Fig.~S1 of the supplementary material). Each edge is labelled at each end with the exit frame of the place at that end (F1--F8, $45^\circ$ apart). Solid: travelled; dashed: FOE evidence checked by depth; dotted: confirmed by the blind VLM. Green: true neighbours; orange: exit differs from the ground truth. Positions and the grey background (depth points) are used only for drawing; the memory stores no coordinates.}
\label{fig:simmap}
\end{figure}

\emph{Setup.} A simulated Clearpath Husky with a RealSense D455 on a pan unit records eight RGB-D frames $45^\circ$ apart at each of 27 places of a furnished house with garden and park (Fig.~\ref{fig:simmap}; world in Fig.~S1), visited in eight drives. Object lists were written by Gemini~3.5 Flash-Lite one frame at a time with a neutral prompt. The ground truth is computed from the collision shapes of the world using the edge definition (a robot-sized path whose points are in line of sight from both places within 10\,m, with no other place on the way): 42 neighbour pairs and 84 exit frames.

\begin{table*}[t]
\centering
\caption{End-to-end navigation in Scenario~2 with the robot--server system of Fig.~\ref{fig:navsys}, from the instruction typed on the dashboard to the goal. Each task starts where the previous one ended, and the start is always recognised from the live 8-frame sweep. Of 21 tasks given on three days, 17 are listed; four were stopped by the operator before any outcome and are not counted. \emph{Start}: start place recognised. \emph{Route}: places planned by Dijkstra's algorithm (numbers of Fig.~\ref{fig:simmap}); every planned route consists of true neighbour pairs. \emph{Hops}: places reached in order / planned. \emph{Stops}: stops recognised as the correct place / stops. \emph{Time}: start sweep, driving, and total from instruction to result. \emph{Goal err.}: distance between the final stop and the recorded goal position. \emph{Clear.}: smallest distance between the robot footprint ($0.99\times0.67$\,m) and the world 0.25--0.60\,m above the floor along the path (negative: overlap with a door frame). \emph{Reached}: goal confirmed by the final sweep with the robot inside the goal place; \emph{stuck (LP)}: the local planner did not move the robot on for more than 45\,s; \emph{wrong stop}: goal confirmed although the robot stood nearer another place.}
\label{tab:e2e}
\footnotesize
\setlength{\tabcolsep}{1.9pt}
\begin{tabular}{@{}rllclccrrrrrrl@{}}
\toprule
 & & & & & & & \multicolumn{3}{c}{Time (s)} & & & & \\ \cmidrule(lr){8-10}
\# & Instruction & Goal & Start & Route (places) & Hops & Stops & Start & Drive & Total & Path & Goal & Clear. & Outcome \\
 & & & & & & & & & & (m) & err. (m) & (m) & \\
\midrule
1 & ``go to the meeting room'' & Meeting Room & \checkmark & 12$\mkern-2mu\rightarrow\mkern-2mu$1 & 1/1 & 1/1 & 52 & 104 & 157 & 7.8 & 0.68 & 0.14 & \textbf{reached} \\
2 & ``go to the meeting room'' & Meeting Room & $\times$ & 12$\mkern-2mu\rightarrow\mkern-2mu$1 & 0/1 & 0/1 & 57 & 89 & 148 & 0.7 & 2.38 & -0.05 & stuck (LP) \\
3 & ``go to the conference room'' & Conference Room & \checkmark & 12$\mkern-2mu\rightarrow\mkern-2mu$13$\mkern-2mu\rightarrow\mkern-2mu$16$\mkern-2mu\rightarrow\mkern-2mu$17$\mkern-2mu\rightarrow\mkern-2mu$3 & 4/4 & 5/5 & 50 & 71 & 292 & 20.6 & 0.25 & 0.30 & \textbf{reached} \\
4 & ``come to Meeting Room'' & Meeting Room & \checkmark & 3$\mkern-2mu\rightarrow\mkern-2mu$17$\mkern-2mu\rightarrow\mkern-2mu$16$\mkern-2mu\rightarrow\mkern-2mu$15 & 3/3 & 4/4 & 45 & 34 & 220 & 8.5 & 0.20 & 0.21 & \textbf{reached} \\
5 & ``go to the bathroom'' & bathroom & \checkmark & 25$\mkern-2mu\rightarrow\mkern-2mu$23$\mkern-2mu\rightarrow\mkern-2mu$22$\mkern-2mu\rightarrow\mkern-2mu$8 & 3/3 & 4/4 & 48 & 192 & 371 & 16.2 & 0.85 & 0.30 & \textbf{reached} \\
6 & ``go to the bathroom'' & bathroom & \checkmark & 12$\mkern-2mu\rightarrow\mkern-2mu$13$\mkern-2mu\rightarrow\mkern-2mu$16$\mkern-2mu\rightarrow\mkern-2mu$17$\mkern-2mu\rightarrow\mkern-2mu$18$\mkern-2mu\rightarrow\mkern-2mu$21$\mkern-2mu\rightarrow\mkern-2mu$22$\mkern-2mu\rightarrow\mkern-2mu$8 & 6/7 & 5/5 & 51 & 180 & 403 & 29.9 & 0.78 & 0.50 & \textbf{reached} \\
7 & ``come to Jhula\_Park'' & Jhula Park & \checkmark & 15$\mkern-2mu\rightarrow\mkern-2mu$16$\mkern-2mu\rightarrow\mkern-2mu$13$\mkern-2mu\rightarrow\mkern-2mu$11$\mkern-2mu\rightarrow\mkern-2mu$10 & 4/4 & 6/6 & 45 & 47 & 306 & 18.0 & 0.90 & 0.45 & \textbf{reached} \\
8 & ``come to the study room'' & Study room & \checkmark & 12$\mkern-2mu\rightarrow\mkern-2mu$13$\mkern-2mu\rightarrow\mkern-2mu$16$\mkern-2mu\rightarrow\mkern-2mu$17$\mkern-2mu\rightarrow\mkern-2mu$3$\mkern-2mu\rightarrow\mkern-2mu$25$\mkern-2mu\rightarrow\mkern-2mu$23$\mkern-2mu\rightarrow\mkern-2mu$9 & 5/7 & 6/6 & 51 & 126 & 381 & 36.0 & 3.96 & 0.14 & \textbf{reached} \\
9 & ``go to the dining hall'' & Dining Hall & \checkmark & 9$\mkern-2mu\rightarrow\mkern-2mu$23$\mkern-2mu\rightarrow\mkern-2mu$22$\mkern-2mu\rightarrow\mkern-2mu$21$\mkern-2mu\rightarrow\mkern-2mu$18 & 2/4 & 2/3 & 38 & 134 & 290 & 12.1 & 4.84 & -0.11 & wrong stop \\
10 & ``go to the passage'' & passage & $\times$ & -- & 0/0 & 0/0 & 38 & 0 & 45 & 0.0 & -- & 0.20 & start not rec. \\
11 & ``go to the Jhula Park'' & Jhula Park & \checkmark & 12$\mkern-2mu\rightarrow\mkern-2mu$13$\mkern-2mu\rightarrow\mkern-2mu$11$\mkern-2mu\rightarrow\mkern-2mu$10 & 1/3 & 5/5 & 50 & 83 & 334 & 9.7 & 11.89 & -0.05 & stuck (LP) \\
12 & ``go to the Jhula Park'' & Jhula Park & \checkmark & 12$\mkern-2mu\rightarrow\mkern-2mu$13$\mkern-2mu\rightarrow\mkern-2mu$11$\mkern-2mu\rightarrow\mkern-2mu$10 & 3/3 & 4/4 & 51 & 67 & 291 & 19.6 & 4.41 & 0.32 & \textbf{reached} \\
13 & ``go to the dining hall'' & Dining Hall & \checkmark & 12$\mkern-2mu\rightarrow\mkern-2mu$13$\mkern-2mu\rightarrow\mkern-2mu$16 & 2/2 & 3/3 & 51 & 51 & 189 & 16.0 & 0.34 & 0.36 & \textbf{reached} \\
14 & ``go to the garage'' & garage & \checkmark & 16$\mkern-2mu\rightarrow\mkern-2mu$17$\mkern-2mu\rightarrow\mkern-2mu$3$\mkern-2mu\rightarrow\mkern-2mu$25$\mkern-2mu\rightarrow\mkern-2mu$23$\mkern-2mu\rightarrow\mkern-2mu$5 & 4/5 & 6/6 & 45 & 93 & 333 & 26.9 & 0.48 & 0.21 & \textbf{reached} \\
15 & ``go to the dinning hall'' & Dining Hall & \checkmark & 12$\mkern-2mu\rightarrow\mkern-2mu$13$\mkern-2mu\rightarrow\mkern-2mu$16 & 2/2 & 3/3 & 49 & 51 & 187 & 16.0 & 0.30 & 0.35 & \textbf{reached} \\
16 & ``come to the Garden'' & garden & \checkmark & 16$\mkern-2mu\rightarrow\mkern-2mu$15$\mkern-2mu\rightarrow\mkern-2mu$14$\mkern-2mu\rightarrow\mkern-2mu$19$\mkern-2mu\rightarrow\mkern-2mu$4 & 3/4 & 3/3 & 46 & 39 & 183 & 19.8 & 1.18 & 0.05 & \textbf{reached} \\
17 & ``go to the Jhula Park'' & Jhula Park & \checkmark & 16$\mkern-2mu\rightarrow\mkern-2mu$13$\mkern-2mu\rightarrow\mkern-2mu$11$\mkern-2mu\rightarrow\mkern-2mu$10 & 3/3 & 4/4 & 58 & 85 & 294 & 18.8 & 3.88 & 0.05 & \textbf{reached} \\
\midrule
\multicolumn{4}{@{}l}{Reached 13/17 (76.5\%)} & \multicolumn{10}{l}{Start recognised 15/17; stops recognised 61/63} \\
\multicolumn{4}{@{}l}{} & \multicolumn{10}{l}{Failures: 2 local planner, 1 start not recognised, 1 wrong stop} \\
\multicolumn{4}{@{}l}{Reached tasks, mean} & & & & 49 & 88 & 277 & 19.6 & 1.40 & 0.26 & \\
\bottomrule
\end{tabular}
\end{table*}

\emph{Use of depth.} Depth is used at three points, with rules fixed on an earlier recording and not tuned afterwards (details in Section~S3). Passage frames must be open in depth in the image centre. An edge must pass through free space: with $d$ the distance between places $u$ and $v$ within a drive and $f_u$ the free range seen by $u$ toward $v$ (capped at $D=10$\,m), a pair is kept if
\begin{equation}
d\le D\ \wedge\ \big(f_u\ge d-\delta\ \vee\ f_v\ge d-\delta\ \vee\ f_u+f_v\ge d+\omega\big),
\label{eq:freespace}
\end{equation}
with $\delta=\omega=0.5$\,m, where the overlap term $\omega$ separates a doorway from a wall seen from both sides. A candidate pair with such a free way is accepted when the VLM (two of three trials) confirms one direction; the other exit is the frame facing the free way.

\emph{Memory quality.} Every edge joins two true neighbours. The tour order and the depth-checked FOE evidence give 19 pairs but leave the house and the park unconnected; the blind VLM adds eight pairs that neither source had found, after which 23 of 27 places are connected and 434 of 512 routes have every exit within one frame. The VLM gave a consistent answer to only one question in four, but when two of three trials agreed it was right in 15 of 17 cases (88\%, 95\% Wilson interval 66--97\%), and the two wrong answers produced no edge.

\emph{The tour limits the recall.} Split by the visibility rule of Eq.~(\ref{eq:vis}), 26 of the 29 directly visible neighbour pairs were found (89.7\%) but only 1 of the 13 pairs that see each other only through a door (7.7\%), and that one was walked. The bedrooms, for example, see no other capture position, so they stay unconnected and cannot be reached; nine further missed pairs cost only a detour. Only three directly visible pairs were missed by the method itself, two of them positions in the same room, the weakest case for the FOE test; the plain simulated textures (median 159 SIFT key points per frame against 924 in Scenario~1) add to this. Even so, the recall (64.3\%) is close to that of Scenario~1.

\begin{table}[t]
\centering
\caption{Route queries in Scenario~2 (50 queries per combination of start and goal given as text or image). Success: start and goal correct, valid route, and every exit within one frame.}
\label{tab:simroute}
\footnotesize
\setlength{\tabcolsep}{3pt}
\begin{tabular}{@{}lccccc@{}}
\toprule
Start $\rightarrow$ goal & T$\rightarrow$T & T$\rightarrow$I & I$\rightarrow$T & I$\rightarrow$I & All \\
\midrule
Start place correct      & 100\% & 100\% & 66\% & 76\% & 85.5\% \\
Goal place correct       & 100\% & 64\%  & 100\% & 74\% & 84.5\% \\
Route found (all valid)  & 72\%  & 68\%  & 58\% & 52\% & 62.5\% \\
Route as short as true   & 58\%  & 54\%  & 38\% & 32\% & 45.5\% \\
All exits exact          & 42\%  & 38\%  & 28\% & 26\% & 33.5\% \\
All exits within one frame & 58\% & 62\% & 50\% & 46\% & 54.0\% \\
\textbf{Success}         & \textbf{58\%} & \textbf{52\%} & \textbf{40\%} & \textbf{38\%} & \textbf{47.0\%} \\
\midrule
Query time (s)           & 0.005 & 0.372 & 0.341 & 0.701 & -- \\
\bottomrule
\end{tabular}
\end{table}

\emph{Route queries.} We ran 200 route queries with start and goal given as text (a place name or an object listed at one or two places) or as an image (a perturbed stored frame removed from the index), 50 per combination (Table~\ref{tab:simroute}; protocol in Section~S3). All 125 returned routes are valid and text queries always reached the intended place; 70\% of image queries were localised correctly, and 75 queries had no route, half because the goal lay in the unconnected bedroom group. When start and goal were correct and a route existed, 86\% succeeded, so image localisation on plain textures, not the memory, limits this test.

\emph{From instruction to path.} Recognising the start from a sweep takes 5.5--13.2\,s on one core, while grounding and Dijkstra's algorithm together take less than 7\,ms; an unreachable goal is reported before the robot moves (Table~S7).

\begin{figure*}[t]
\centering
\includegraphics[width=\textwidth]{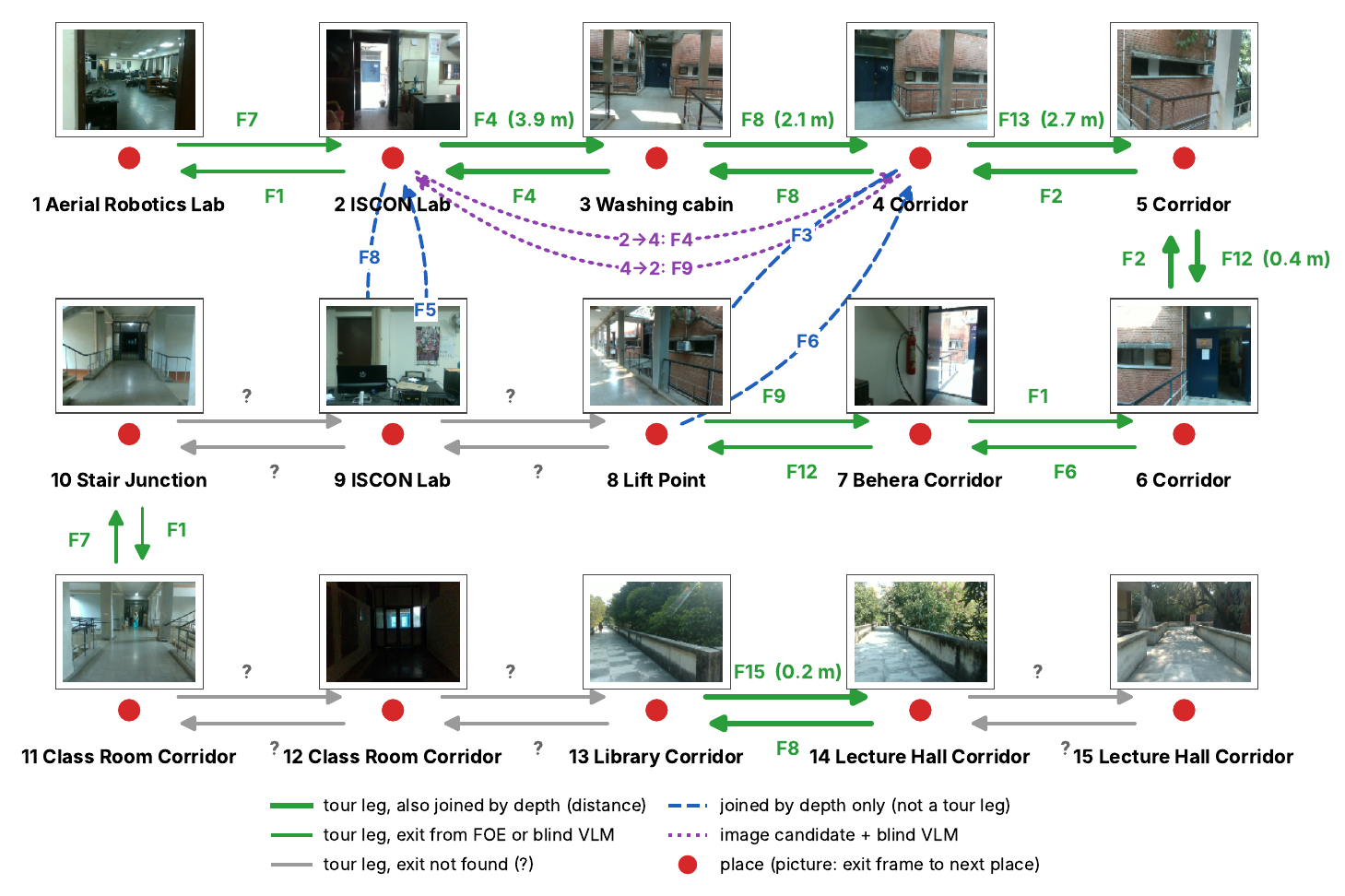}
\caption{Perception memory of Scenario~3 (Husky A200 with RealSense D435i, odometry not used): 15 places in tour order, each with its exit frame toward the next place (F1 where none was found); schematic layout, as no positions were recorded. Thick green: tour leg also found by the depth relation (with distance); thin green: exit from the FOE test or blind VLM; grey ``?'': no exit frame; blue dashed: joined by depth only; purple dotted: image candidate confirmed by the blind VLM. Labels sit near the start of each arrow.}
\label{fig:realmap}
\end{figure*}

\emph{End-to-end navigation.} Table~\ref{tab:e2e} reports the complete loop of Fig.~\ref{fig:navsys}, from the typed instruction to the goal confirmed by the final sweep. Of 17 tasks, 13 reached the goal (76.5\%). The steps that use the memory were reliable: every instruction was grounded, the start was recognised in 15 tasks, every planned route consisted of true neighbours, and 61 of 63 stops were recognised as the correct place. Two failures came from the local planner at a door, one from an unrecognised start in the passage and one from a stop confirmed although the robot stood nearer the passage. A successful task took 157--403\,s for 7.8--36.0\,m, most of it in the sweeps (median 73\% of the time), and no successful task came closer than 0.05\,m to an obstacle.

\subsection{Scenario 3: Real Robot Tour with RGB-D and without Odometry}
\label{sec:realrgbd}

\emph{Setup.} We drove a Clearpath Husky A200 carrying an Intel RealSense D435i through the building in one continuous 43-min tour and recorded, at each of 15 places, a turn on the spot with colour and aligned depth (Fig.~\ref{fig:realmap}). Neither wheel odometry nor the camera's inertial unit was used, and no place position is known; the tour order is the only reference.

\emph{Replacing odometry.} The quantities that the robot of Scenario~2 obtains from its pan joint and odometry are taken from images and depth (details in Section~S3). The view directions follow from the rotation between overlapping frames of one place, combined by least squares so that one turn closes at $360^\circ$; the focal length ($f=630$\,px) is the value that makes all frame pairs most consistent with a pure rotation, and it agrees with the rotation obtained from depth to within $1^\circ$. The relation between two places comes from PnP: matched points of a frame of $A$ are lifted to 3D with depth and the pose of a frame of $B$ is solved with RANSAC, which gives the direction and distance of $B$ and the exit frames in both directions. A pair is accepted when several frame pairs agree.

\emph{Results.} Without the tour order, the FOE test alone joined two place pairs and the depth relation seven, five of them tour legs, at measured distances of 0.2--3.9\,m (Table~\ref{tab:results}). Three joined pairs are not tour legs and must be confirmed on site before routes through them are executed. Nine tour legs were not found because their scans share no view within the depth range; they remain travelled edges. A single perturbed view was recognised at the right place for 88.2\% of the frames.

\emph{Capture rule.} Perception found fewer relations than in Scenarios~1 and~2 because the turns did not follow the capture rule of Eq.~(\ref{eq:nframes}): it asks for steps of at most $27^\circ$, but 103 of the 189 steps were wider and 49 had no overlap. Scenario~3 thus shows that all geometry of the memory can be recovered from a real RGB-D camera without odometry, and that a reliable memory needs a turn that follows the capture rule, as a pan unit guarantees.

\subsection{Summary of the Three Scenarios}
\label{sec:summary}
Wherever ground truth exists, no route was planned through a pair of places that are not neighbours, the edge precision was 100\%, and about 94\% of the decided exits were correct (Scenario~1) or within one frame (Scenario~2). The recall is set mainly by how the tour was recorded: the visibility rule explains almost all missed pairs in Scenario~2 and the capture rule the weaker evidence in Scenario~3. In closed-loop simulation the failures came from motion execution and from recognition at single stops rather than from the memory; the closed-loop evaluation on the real robot follows.

\begin{table}[t]
\centering
\caption{Closed-loop navigation in three real environments. Success: tasks in which the goal was reached, with the 95\% Wilson interval. SPL: Eq.~(\ref{eq:spl}). Goal err.: mean distance between the final robot position and the goal. Time: mean time from the instruction to the result. Stops: intermediate stops recognised as the correct place. ``All'' pools the 128 tasks; its SPL, goal error, time and stops are task-weighted means.}
\label{tab:realloop}
\scriptsize
\setlength{\tabcolsep}{2.4pt}
\begin{tabular}{@{}lccccccc@{}}
\toprule
Env. & Tasks & Reached & Success, \% [95\% CI] & SPL & Err. (m) & Time (s) & Stops (\%)\\
\midrule
A & 30 & 25 & 83.3 [66.4, 92.7] & 0.72 & 0.26 & 255.7 & 85.5\\
B & 46 & 36 & 78.3 [64.4, 87.7] & 0.68 & 0.10 & 345.6 & 82.6\\
C & 52 & 39 & 75.0 [61.8, 84.8] & 0.65 & 0.29 & 498.8 & 78.3\\
\midrule
All & 128 & 100 & 78.1 [70.2, 84.4] & 0.68 & 0.21 & 386.8 & 81.5\\
\bottomrule
\end{tabular}
\end{table}

\subsection{Closed-Loop Navigation in Three Real Environments}
\label{sec:realloop}
To evaluate the complete loop outside simulation, the robot executed 128 typed instructions in three real environments with the robot--server system of Fig.~\ref{fig:navsys}, from the instruction to the goal confirmed by the final sweep. The environments are larger than those of Scenarios~1--3 and include outdoor areas: \emph{A}, five classrooms, two corridors, a kitchen and a garden ($30\times50$\,m); \emph{B}, an academic area with four cabins, three laboratories, two corridors and a park ($80\times120$\,m); and \emph{C}, an outdoor campus area with a field, a park, a car park, two buildings and three corridors ($200\times140$\,m).

\emph{Metrics.} As in simulation, a task is successful when the final sweep confirms the goal place; success is not judged by a distance threshold, and the robot typically stops 1.0--2.0\,m from the goal, closer indoors. Besides the success rate with its 95\% Wilson interval, we report the success weighted by path length~\cite{anderson2018evaluation},
\begin{equation}
\mathrm{SPL}=\frac{1}{N}\sum_{i=1}^{N} S_i\,\frac{L_i}{\max(P_i,L_i)},
\label{eq:spl}
\end{equation}
where $S_i=1$ if task $i$ reached the goal and $0$ otherwise, $L_i$ is the shortest path from the start to the goal (measured on the floor plan or with a tape), and $P_i$ is the path driven by the robot.

\emph{Results.} Of the 128 tasks, 100 reached the goal (78.1\%, 95\% Wilson interval 70.2--84.4\%), with an SPL of 0.68 and 81.5\% of the intermediate stops recognised correctly (Table~\ref{tab:realloop}). The success rate in the smallest environment (83.3\%) is close to that in simulation (76.5\%, Table~\ref{tab:e2e}), so the loop transfers to the real robot. Success, SPL and stop recognition decrease from Environment~A to the outdoor Environment~C, and the mean time per task nearly doubles, but the 95\% intervals overlap, and 30--52 tasks per environment are too few to establish that the decrease is significant. SPL divided by the success rate is 0.86--0.87 in every environment: a successful task drove about 1.15 times the shortest path, as expected from a route through the stored places. Five example runs from a separate session, with instructions, driven and shortest paths, are listed in Table~S8 of the supplementary material.

\section{DISCUSSION AND LIMITATIONS}
\label{sec:discussion}

\emph{Scale and ground truth.} The three scenarios cover 12, 27 and 15 places in two real buildings and one simulated house; several ablation differences amount to one or two exits, and only 19 of the 34 true directed edges of Scenario~1 have a known exit frame. Scenario~3 is scored against the tour order only, so pairs joined by perception outside the tour must be confirmed before routes through them are executed. Larger buildings, several floors and repeated tours are needed for firm conclusions.

\emph{VLM judge.} Scenario~1 used Claude models and Scenarios~2 and~3 Gemini~3.5 Flash-Lite, which agreed on a consistent answer at different rates (Tables~\ref{tab:ablation} and~\ref{tab:results}); a systematic comparison is left open. Text read from signs (e.g.\ a room number) is visual evidence, but it means that the judge is not blind to signage.

\emph{End-to-end evaluation.} Closed-loop execution was evaluated in simulation (17 tasks) and in three real environments (128 tasks, success rate 78.1\%, SPL 0.68). Neither includes a baseline system run under the same conditions or designed as a benchmark, and the memory was not evaluated on the standard VLN benchmarks R2R~\cite{anderson2018vln} or REVERIE~\cite{qi2020reverie}; these provide panoramic graphs with fixed connectivity and therefore do not exercise the construction of the graph and its exit frames from a single tour. A baseline comparison is left for future work.

\emph{Odometry and texture.} The free-space check of Scenario~2 uses scan positions within one drive only to know where to look; Scenario~3 shows that this can come from depth alone. Plain simulated textures limited image localisation more than the memory did.

\emph{Memory update and network.} The update rule has not been evaluated, and the memory has not been tested in scenes whose layout changes over time. The VLMs are cloud services and the image processing runs on a server, so construction and instruction parsing need an internet connection, and execution needs the robot--server link.

\emph{Tour quality and passages.} The recall depends on where the robot stops more than on any parameter of the method (Section~\ref{sec:sim}). The visibility and capture rules (Eqs.~(\ref{eq:vis}) and~(\ref{eq:nframes})) are at present guidelines for the person who gives the tour; the robot could check both from its depth images and frame overlap and ask for an extra stop or frame. The construction also assumes that every travelled passage can be travelled back; one-way or sometimes-locked doors must be marked by the administrator.

\section{CONCLUSION AND FUTURE WORK}
We presented a perception memory map that lets a service robot remember its workplace after a single guided tour. Nodes are $360^\circ$ frame sets with text memories of objects and passages, directed edges store the frame that shows the way to the neighbour, and planning returns a list of images to face. Connectivity comes from the tour order, exit frames from a focus-of-expansion test with a passage prior and from depth, and the remaining cases from a blind, agreement-based VLM protocol. In three test scenarios the memory reached 100\% edge precision wherever ground truth was available, with 94.4\% of the decided exits correct on real smartphone data and 94.4\% within one frame in simulation; in closed-loop simulation 13 of 17 instructed goals were reached, on a real robot without odometry all geometry of the memory was recovered from images and depth, and in three real environments 100 of 128 instructed tasks reached the goal (78.1\%, SPL 0.68). Future work will compare the system with a baseline under the same conditions, check the visibility and capture rules during the tour, evaluate the memory update over long-term operation, and extend the memory to several floors.

\FloatBarrier
\bibliographystyle{IEEEtran}   
\bibliography{ref}

\clearpage


\section*{Supplementary material}

# Supplementary Material for “Human-Inspired Perception Memory for Service Robots: Learning Places and Exit Views from a Single Guided Tour”

Praveen Kumar, K. R. Guruprasad, and Tushar Sandhan

This document complements the main paper with the details that are not needed to follow its argument: an alternative execution of exit frames (S1), the grounding of task locations (S2), experimental details (S3), and the complete results of the three test scenarios and example runs of the real closed-loop evaluation (S4). Equation, figure, table and section numbers without the prefix S refer to the main paper.

## S1. Executing an Exit Frame from a Single View

The robot of the main paper executes each hop with sweeps and next-place views (Section V-D). This section gives a simpler variant that executes an exit frame from one aligned view and needs no sweep while driving.

The memory says *what* the robot should see when it leaves a node, not *how far* the next node is. The distance is measured at execution time from the depth image of the live view. Each step of the plan $\Pi$, with stored frame $I^x = I^x_u$, is executed in four parts.

*1) Coarse turn.* The robot knows which stored frame $k$ of $u$ it currently faces (from the arrival check of the previous step, or from localisation). It turns by $\mathrm{wrap}(\psi^x_u - \psi^k_u)$, so that the exit frame is approximately in view.

*2) Fine alignment.* Keypoints of the live image $I_t$ and of $I^x$ are matched as in Section V-E (RootSIFT, ratio test, fundamental matrix by RANSAC). For a pinhole camera with focal length $f_x$ and principal point $c_x$, the bearing of image column $u$ is $\beta(u) = \arctan\big((c_x - u)/f_x\big)$, positive to the left. With $n$ inlier pairs $(\mathbf{p}^t_i, \mathbf{p}^x_i)$, the remaining heading error is

$$\delta = \underset{i=1..n}{\mathrm{med}} \Big(\beta\big(u^t_i\big) - \beta\big(u^x_i\big)\Big), \tag{S1}$$

and the robot turns by $\delta$ (to the left if $\delta > 0$) until $|\delta| < \epsilon_\psi$. The median is robust to wrong matches and to the parallax of near objects. If fewer than $n_{\min}$ inliers are found, the robot turns the camera in steps of $\Delta\theta$ and searches for the exit frame around the expected direction.

*3) Target estimation.* After alignment, the inlier keypoints of the live image lie on what the exit frame shows in the direction of the next node: a door frame, the continuing corridor, or objects in the next room. Each keypoint with a valid depth $z_i = D_t(\mathbf{p}^t_i) \in [z_{\min}, z_{\max}]$ is back-projected and transformed into the robot frame,

$$\mathbf{P}_i = \mathbf{R}_{bc}\, z_i\, \mathbf{K}^{-1} \big[u^t_i,\, v^t_i,\, 1\big]^\top + \mathbf{t}_{bc}, \tag{S2}$$

where $\mathbf{K}$ is the camera matrix and $(\mathbf{R}_{bc}, \mathbf{t}_{bc})$ the camera pose on the robot (including the pan angle). The target is the median of the ground-plane coordinates, $\mathbf{p}^* = \big(\mathrm{med}_i\, P_{i,x},\ \mathrm{med}_i\, P_{i,y}\big)$, at range $r = \|\mathbf{p}^*\|$.

*4) Motion with a stop distance.* The subgoal lies on the line to the target, a stop distance $d_s$ before it:

$$\mathbf{g} = \begin{cases} \big(1 - d_s/r\big)\, \mathbf{p}^*, & r > d_s, \\ \mathbf{0}, & \text{otherwise}, \end{cases} \qquad d_s = \tfrac{1}{2}L + m_s, \tag{S3}$$

where $L$ is the robot length and $m_s$ a safety margin, so that the front of the robot stops $m_s$ before the observed surface. The subgoal is transformed into the odometry frame with the robot pose at the time of the image and sent to the local planner, which drives to it and avoids obstacles on the way using the same depth stream [1] of the main paper. Odometry is used only until the subgoal is reached, so drift cannot accumulate over more than one step.

*Arrival check and next step.* At the subgoal, the live view is localised against the frames of the next node $v$ and its neighbours (Section V-E). If $v$ is recognised, the step is complete; the recognised frame gives the heading for the coarse turn of the next exit frame $x_{vw}$, and the procedure repeats. If $v$ is not recognised, typically because the next node lies farther than the visible target, steps 2–4 are repeated with the same exit frame, at most $M$ times. In the last step of a leg, the target frame ($k_o$ or $k_h$) takes the place of the exit frame, and the target is the detected object or person, so the robot stops $d_s$ in front of it. If an exit frame cannot be found or the next node is not recognised after $M$ attempts, the robot stops, records a $360^\circ$ panorama with the pan camera and asks the administrator for help on the dashboard. The frames captured during the task are also used for the memory update of Section III-D. Algorithm S1 summarises the execution.

**Algorithm S1** Execution of a task plan $\Pi$

**Require:** plan $\Pi$ of Eq. (10), current node $u$, current frame $k$

```
for each step $(u \to v,\ x)$ in $\Pi$ do
  turn by $\mathrm{wrap}(\psi_u^x - \psi_u^k)$    coarse turn
  for attempt $= 1, \ldots, M$ do
    repeat
      match $I_t$ with $I_u^x$; compute $\delta$ by Eq. (S1); turn by $\delta$
    until $|\delta| < \epsilon_\psi$ or fewer than $n_{\min}$ inliers
    if fewer than $n_{\min}$ inliers then
      search by turning the camera in steps of $\Delta\theta$
    end if
    back-project inliers by Eq. (S2); target $\mathbf{p}^*$; subgoal $\mathbf{g}$ by Eq. (S3)
    local planner drives to $\mathbf{g}$ with obstacle avoidance
    if node $v$ recognised in the live view (frame $k'$) then
      $u \leftarrow v$, $k \leftarrow k'$; update the memory of $v$; break
    end if
  end for
  if $v$ not recognised then
    stop, record a panorama, ask the administrator
  end if
end for
```

## S2. Grounding the Three Locations

This section details the grounding summarised in Section V-B of the main paper.

*Robot.* The current node $s$ is the node the robot last reached on a route. If the robot has been moved or has just started, $s$ is found by localising the current camera view in the memory, as described in Section V-E. The recognised frame also gives the robot's heading relative to the stored frames of $s$.

*Object.* The object name is matched against the object lists of all node text files $T_v$. Each match gives a pair $(v, k)$: node $v$ and the frame $k$ in which the object was seen. Entries from the list of *movable* objects are as recent as the last visit $t_v$ of the node; entries from the *stable* list are assumed to stay. If the object is not listed in any node, which is common for small items such as a glass, the parser is asked a second, constrained question: given the place names and the stored object lists, which places most likely contain the object? (For a glass of water: a node whose list contains a kitchen counter, sink, refrigerator or water dispenser.) The answer is a ranked list of nodes $\mathcal{O}$, and the nodes are visited in that order until the object is detected in the live view. The hint $\hat{o}_{\mathrm{src}}$ of Eq. (9), if present, is placed first.

*Instructor.* The speaker is identified among the registered users. For every user $p$, the memory keeps a record $(p,\ h_p,\ t_p)$ with the node $h_p$ where the user was last seen by the robot or last gave a request, and the time $t_p$. The destination node $h$ is then taken from the first available source: (i) a place named in the request (“bring it to the study”); (ii) the last known node $h_p$, if $t_p$ is recent; (iii) the user's usual place, entered by the administrator during teaching (e.g. their bedroom or desk). If none of them applies, the robot asks back (“Where are you?”) instead of guessing. On arrival, the robot looks for the person in the live view; when found, $h_p$ and $t_p$ are updated.

TABLE S1
Performance of the proposed construction (geometric stage B4 followed by blind VLM adjudication D1) in Scenario 1.

| Group | Metric | Value |
| --- | --- | --- |
| Dataset | Nodes / frames (22–26 per node) | 12 / 279 |
| | Object entries in node text files | 229 |
| | Node pairs tested (all pairs) | 66 |
| Edges | Precision / recall | 100% / 70.6% |
| | False edges on known non-edges | 0 of 2 |
| Exit frames | Coverage / accuracy / overall | 94.7 / 94.4 / 89.5% |
| | T, decided by geometry | 10/11 correct |
| | T, “?” filled by VLM | 6 (5/5 checkable) |
| | VS, geometry + VLM | 2/2 correct |
| | Confidence high / medium / low | 3/3, 3/4, 4/4 |
| Routes (132) | Found / valid | 132 / 132 |
| | As short as ground truth | 74 |
| | All exits given and correct | 45 |
| | Correct where known, rest not in GT | 20 |
| | An exit missing | 32 |
| | Contain the wrong exit $8 \to 7$ | 35 |
| VLM | Questions (two trials each) | 31 |
| | Accepted / left open | 8 / 23 |
| | Accepted and wrong (7 checkable) | 0 |
| Time | Matching + FOE evidence, 66 pairs (2 CPU cores) | 17.5 min |
| | Edge decisions, cached evidence | 36 s |
| | Dijkstra, one route | 0.03 ms |

GT: ground truth. T: travelled edge; VS: untravelled edge confirmed by the VLM. A single wrong exit ($8 \to 7$: F5 instead of F7) lies on 35 of the 132 routes.

TABLE S2
Perception memory of Scenario 3 (Husky A200 with RealSense D435i, odometry not used; Fig. 9 of the main paper). Perception-only results are scored against the tour order, the only reference available: a pair outside the tour may still be a true neighbour.

| Group | Metric | Value |
| --- | --- | --- |
| Data | Places / RGB-D frames (7–32 per place) | 15 / 204 |
| | Tour legs (consecutive places) | 14 |
| | Objects in the node text (VLM + depth) | 784 |
| Frame directions | Steps measured from the images | 140 / 189 |
| | Steps wider than the capture rule ($27^\circ$) | 103 / 189 |
| | Focal length, self-calibrated | 630 px |
| | PnP rotation vs. image yaw | $< 1^\circ$ |
| Joined places, no tour order | FOE test only: pairs (tour legs) | 2 (2) |
| | Depth (PnP): pairs (tour legs) | 7 (5) |
| | Tour legs found | 5/14 (36%) |
| | Found pairs that are tour legs | 5/7 (71%) |
| | Dropped by neighbours only | 3–5 |
| Final memory | Directed edges (tour+depth / tour / depth / VLM) | 34 (10/18/4/2) |
| | Exit frames known | 24/34 |
| | Blind VLM: questions | 50 |
| | unknown exits filled | 2 of 14 |
| | image exits confirmed / contradicted | 3 / 2 of 12 |
| | new pairs (kept after depth check) | 2 (1) |
| Routes (Dijkstra) | Ordered pairs: route found | 210 / 210 |
| | Every exit frame known | 70 |
| | Shorter than the tour (non-tour links) | 100 |
| | Hops mean / max | 3.74 / 9 |
| | Time per query, median / max | 26 / 51 $\mu$s |
| Start recognition | Correct place from one perturbed view | 180/204 (88.2%) |
| | Time per view (median) | 0.38 s |
| Time | Image evidence (FOE), 105 place pairs | 428 s |
| | Depth relations (PnP), 105 place pairs | 361 s |
| | Blind VLM, 50 questions $\times$ 3 trials | 1960 s |

TABLE S3
PERCEPTION MEMORY OF THE 27 SIMULATED PLACES (GAZEBO GROUND TRUTH). EXIT ACCURACY: EXACT FRAME, AND WITHIN ONE FRAME ($\pm 45^\circ$). ROUTES: ALL $27 \times 26 = 702$ ORDERED PLACE PAIRS.

| | Order + RGB + depth | + blind VLM |
| --- | --- | --- |
| Place pairs found | 19 | 27 |
| Edge precision | 100% (19/19) | 100% (27/27) |
| Edge recall | 45.2% (19/42) | 64.3% (27/42) |
| Directed edges | 38 | 54 |
| Exit exact | 81.6% (31/38) | 81.5% (44/54) |
| Exit within one frame | 94.7% (36/38) | 94.4% (51/54) |
| Routes found | 224 | 512 |
| Routes as short as true | 112 | 316 |
| Routes, all exits exact | 114 | 251 |
| Routes, all exits $\pm 1$ | 166 | 434 |

TABLE S4
BLIND VLM STEP ON THE 27 PLACES (GEMINI 3.5 FLASH-LITE, THREE TRIALS PER QUESTION, TWO MUST AGREE). AN ANSWER IS CORRECT IF IT NAMES THE TRUE EXIT FRAME OF A TRUE NEIGHBOUR PAIR.

| Question | Asked | Agreed | Correct | Wrong |
| --- | --- | --- | --- | --- |
| Check of an existing edge | 38 | 9 | 9 | 0 |
| New candidate pair | 34 | 8 | 6 | 2 |
| Total | 72 | 17 (24%) | 15 (88%) | 2 |

TABLE S5
RECALL OF THE 27-PLACE MEMORY SPLIT BY THE VISIBILITY RULE EQ. (3). *Directly visible*: THE STRAIGHT SEGMENT BETWEEN THE TWO CAPTURE POSITIONS IS FREE OF OBSTACLES AT CAMERA HEIGHT AND AT MOST 10 M LONG. *Not directly visible*: THE PLACES ARE CONNECTED ONLY THROUGH A POINT VISIBLE FROM BOTH, E.G. A DOOR.

| True neighbour pairs | Pairs | Found | Recall |
| --- | --- | --- | --- |
| Directly visible | 29 | 26 | 89.7% |
| Not directly visible | 13 | 1 | 7.7% |
| All | 42 | 27 | 64.3% |

TABLE S6
INSTRUCTIONS GROUNDED ON THE LEARNED MAP OF SCENARIO 1 (CONFIGURATION D1 IN TABLE III OF THE MAIN PAPER). EACH ROUTE IS A LIST OF EXIT FRAMES; THE LAST FRAME IS THE ONE SHOWING THE OBJECT.

| |
| --- |
| **“Go to the UR10”**, robot at node 6. Lookup: UR10 in node 1, F7.<br>Route: $6 \xrightarrow{F7} 7 \xrightarrow{F1} 1$, face F7. All exits correct. |
| **“Take me to the lift”**, robot at node 3. Lookup: lift in node 8, F1.<br>Route: $3 \xrightarrow{F1} 1 \xrightarrow{F1} 7 \xrightarrow{F7} 8$, face F1. All exits correct. |
| **“Bring the drone”**, robot at node 10. Lookup: drone in node 1 (F5) and node 2 (F15); node 1 is fewer hops away.<br>Route: $10 \xrightarrow{F12} 9 \xrightarrow{F6} 8 \xrightarrow{F5} 7 \xrightarrow{F1} 1$, face F5. Exit $8 \rightarrow 7$ is wrong (ground truth F7). |

## S3. EXPERIMENTAL DETAILS

### *A. Implementation*

All scenarios use the same code and the FOE parameters of Section IV-B; SIFT features are extracted from frames with a maximum side of 960 pixels (1500 per frame in Scenario 1, 4000 in Scenarios 2 and 3). The blind adjudication of Section IV-E is implemented for the Gemini, OpenAI and Anthropic programming interfaces; one fresh model instance answers each trial. All other steps are deterministic, and no manual edges are used in any reported result. Scenario 1 was processed on a cloud machine with two virtual CPU cores (Intel Xeon, 2.1 GHz); Scenarios 2 and 3 on a server with $2\times$Intel Xeon E5-2683 v4 (64 threads, 503 GB RAM, no GPU), Python 3.9, OpenCV 4.12 and NumPy 2.0. In Scenario 2 the robot software (ROS Noetic, Gazebo 11, the CMU autonomy stack for terrain analysis, local planning and path following) ran on a desktop computer connected to the server over the laboratory network. Times are wall-clock times of one Python process unless stated otherwise.

### *B. Scenario 1: smartphone frames*

We recorded 12 places in a multi-storey building: laboratories (one of them at two positions), a classroom, corridors, a corridor–stair junction and a lift junction. At each place we turned a smartphone on the spot while recording a portrait video. Frames were extracted by estimating the yaw from the horizontal image shift between frames (ORB matching with phase correlation as a fallback), calibrating the field of view by closing the loop after one turn, and taking the sharpest frame near each target yaw of Eq. (2) with $\rho = 0.5$. The estimated horizontal field of view was $28.4^\circ$–$33.3^\circ$ (median $32.2^\circ$), which gives 22–26 frames per place. The node text files (229 object entries) were written by a VLM from the frames and reviewed by us. The passage frames were derived from stable entries whose names denote a way out (doorway, door, corridor, walkway, ramp, stairs, lift, entrance, exit) and that lie in front of the camera; our current prompt asks for an explicit per-frame passage list instead, because an object list names each object only once (the adjacent doorways in F17 and F18 of node 1 were listed as one, Fig. 2). The tour visited the places in the order $1, 3, 1, 4, 2, 5, 6, 7, 8, 9, 10, 11, 12$.

### *C. Scenario 2: simulated house and use of depth*

A Clearpath Husky in a Gazebo model of a furnished house with garden and park carries a simulated Intel RealSense D455 on a pan unit and records, at each place, eight RGB-D frames $45^\circ$ apart with their directions. We drove the robot with goal clicks and named each place when it was scanned. The 27 places (Fig. 8) are rooms, several positions in the larger rooms, five places along the central passage, and places in the garden and park. The session time stamps give the exploration order; Gazebo was restarted between some sessions, so the tour consists of eight separate drives. The object lists were written by Gemini 3.5 Flash-Lite one frame at a time with a neutral prompt that names neither the place nor other frames; object distances and the merging of repeated detections come from depth (10–39 objects per place). Because the world model is known, we computed the ground truth from its collision shapes with the definition of the edge rule: a robot-sized path exists, a point on it is in line of sight from both places at camera height within 10 m, and no other place lies on the way. This gives 42 neighbour pairs (84 directed edges with their exit frames).

Four steps were adapted to RGB-D data; their rules and thresholds were fixed on an earlier recording of 13 places and not changed afterwards.

TABLE S7
From the user's instruction to the directed-edge path in Scenario 2. *Start*: the place recognised from an 8-frame sweep (whole-memory retrieval and heading vote, Section V-D), replayed from perturbed and turned stored frames of the start place. *Goal*: grounded from the instruction by name or object (rule-based, no language model); among places with the same name, the one with the fewest hops. *Route*: places returned by Dijkstra's algorithm (numbers of Fig. 8). All nine routes are valid with every exit within one frame of the true exit; † longer than the true shortest route because of a missing edge. Times: one Python process on the server of Section VI-A, mean of three runs, network transfer not included.

| | | | | | | Time | | |
|---|---|---|---|---|---|---|---|---|
| # | Instruction | Start | Goal | Route (places) | Hops | Start (s) | Goal (ms) | Path (ms) |
| 1 | “come to the study room” | 12 Husky Station | 9 Study room | 12→13→16→17→3→25→23→9 | 7† | 12.8 | 2.32 | 3.21 |
| 2 | “go to the dining hall” | 12 Husky Station | 16 Dining Hall | 12→13→16 | 2† | 12.6 | 1.00 | 3.20 |
| 3 | “go to the garage” | 9 Study room | 5 garage | 9→23→5 | 2† | 5.5 | 0.74 | 2.95 |
| 4 | “go to the meeting room” | 3 Conference Room | 15 Meeting Room | 3→17→16→15 | 3 | 6.8 | 0.88 | 3.12 |
| 5 | “go to the Jhula park” | 23 Passage | 10 Jhula Park | 23→25→3→17→16→13→11→10 | 7 | 6.4 | 0.97 | 3.01 |
| 6 | “take me to the conference room” | 16 Dining Hall | 3 Conference Room | 16→17→3 | 2 | 8.6 | 0.93 | 3.06 |
| 7 | “go back to the Husky station” | 5 garage | 12 Husky Station | 5→23→25→3→17→16→13→12 | 7† | 5.5 | 1.29 | 3.08 |
| 8 | “go to the bathroom” | 14 Meeting Room | 8 bathroom | 14→19→20→21→22→8 | 5 | 8.0 | 0.79 | 2.99 |
| 9 | “go to the refrigerator” | 10 Jhula Park | 17 Dining Hall | 10→11→13→16→17 | 4 | 13.2 | 3.85 | 3.03 |
| 10 | “go to the Dally bed room” | 19 Passage | 6 Dally Bed Room | *no route (place not connected)* | – | 7.3 | 1.28 | 2.99 |

TABLE S8
Five example runs of the closed-loop evaluation in real environments (Section VI-F of the main paper), from a separate session; they are not part of the means of Table VII of the main paper. Final dist.: distance between the final robot position and the goal. Driven: path driven by the robot ($P_i$). Shortest: shortest path to the goal ($L_i$). SPL: $L_i/\max(P_i, L_i)$ for a reached goal. Hops: places (directed edges) traversed along the planned route. Stops: whether every intermediate stop was recognised as the correct place.

| # | Instruction | Reached | Final dist. (m) | Driven (m) | Shortest (m) | SPL | Time (s) | Hops | Stops |
|---|---|---|---|---|---|---|---|---|---|
| 1 | “Go to the Microgrid Lab.” | yes | 0.70 | 8.23 | 6.5 | 0.79 | 30 | 3 | all |
| 2 | “Come to the lecture room WL210” | yes | 1.67 | 26.45 | 20.0 | 0.76 | 70 | 6 | all |
| 3 | “Hi, Robogo, come to Aerial Robotics Lab.” | yes | 1.28 | 8.20 | 6.0 | 0.73 | 25 | 4 | all |
| 4 | “First, go to the class rooms corridor and then come to the ISCON Lab.” | yes | 1.18 | 32.56 | 26.8 | 0.82 | 120 | 8 | all |
| 5 | “Go to the lift location.” | yes† | 2.45 | 18.78 | 12.5 | 0.67 | 84 | 4 | all |
| | Mean | | 1.46 | 18.84 | 14.4 | 0.75 | 66 | 5 | |

† Goal place confirmed by the final sweep although the robot stopped 2.45 m from the goal; success is decided by recognising the goal place, not by distance.

1) *Passage frames* are frames in which the VLM names a passage object in front of the camera and the depth at camera height in the middle of the image is open for at least 1.5 m; a frame whose middle is open for more than 4 m is a passage frame without a name.

2) *Free-space check.* An edge must pass through open space and not through a wall. With $d$ the distance between places $u$ and $v$ (from the tour) and $f_u$ the free range seen by $u$ toward $v$ (nearest depth point 1.0–1.8 m above the floor, capped at $D = 10$ m), a pair is kept if

$$d \leq D \wedge \left(f_u \geq d-\delta \vee f_v \geq d-\delta \vee f_u+f_v \geq d+\omega\right), \tag{S4}$$

with $\delta = \omega = 0.5$ m, and no other place lies within 1 m of the segment $uv$. The overlap term $\omega$ separates a doorway, through which the two free ranges overlap, from a wall seen from both sides. Undecided exits take the frame that faces the free way.

3) *Voting.* Each VLM question is asked in three blind trials, and two must name the same frame. A candidate pair with a free way in the sense of Eq. (S4) is accepted when one direction is confirmed; the other exit is the frame facing the free way.

4) *Feature extraction.* Rendered frames are small and smooth, so they are enlarged twice before SIFT; the FOE thresholds are unchanged.

## *D. Scenario 2: route-query protocol*

To test the memory as the robot uses it, we ran 200 route queries, 50 for each combination of start and goal given as text (T) or image (I), between places connected in the ground truth (Table VI). A text query is a place name or, in 30% of the queries, an object that the node text lists at one or two places only (e.g. “refrigerator”). An image query is a stored frame of the true place that is cropped, rotated, changed in brightness, corrupted with noise and JPEG compression, and removed from the index, so that it can be recognised only through the other frames of the place (Section V-E). All 125 routes that the memory returned are valid, and text queries always reached the intended place. Of the 200 image queries, 70% were localised at the true place; 75 queries had no route, 38 because start or goal lies in the unconnected bedroom group and 37 because an image could not be localised. When start and goal were correct and a route existed (109 queries), 86% succeeded end to end. Image localisation on the plain textures, not the memory or the planner, therefore limits this test.

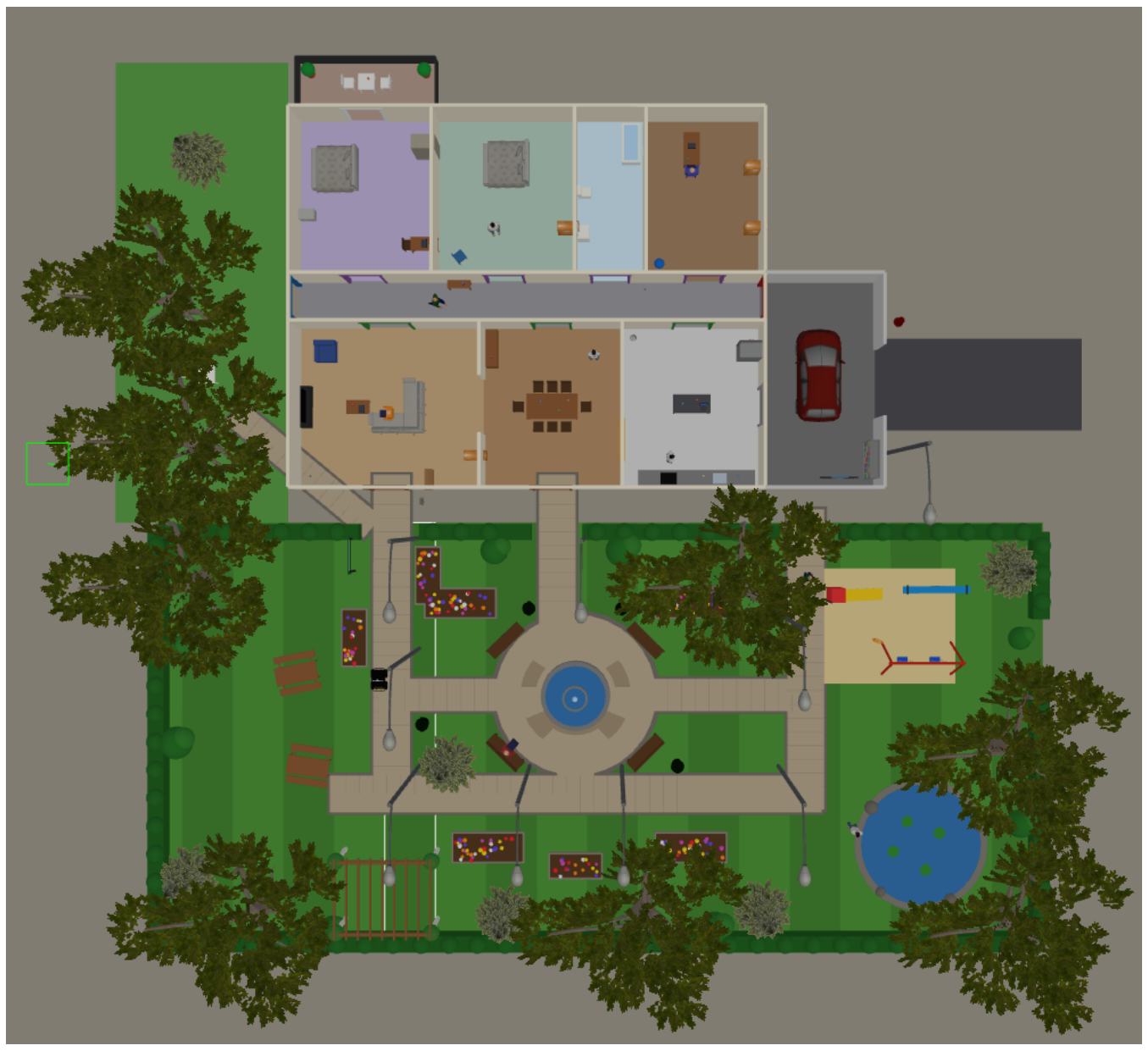

Fig. S1. Top view of the Gazebo world of Scenario 2: bedrooms, bathroom and study along the upper side, the central passage, meeting room, dining hall and conference room, the garage with its driveway on the right, the balcony at the top, and the garden with fountain, paths, playground, pond and park below.

### *E. Scenario 3: replacing odometry*

The three quantities that the robot of Scenario 2 obtains from its pan joint and odometry were taken from the images and depth. (i) *View directions.* Frames of one place differ by a rotation of the camera on the spot, so the matched SIFT points of two overlapping frames give their relative rotation by aligning their viewing rays (Kabsch on the RANSAC inliers); all overlapping pairs of a place are combined by least squares, and one turn closes at $360^\circ$. (ii) *Focal length.* We take the value that makes all frame pairs most consistent with a pure rotation, $f = 630\,\text{px}$; the factory calibration was not used. The rotation between consecutive frames obtained independently from depth (below) agrees with the image-based step to within $1^\circ$. (iii) *Relation between places.* The matched points of a frame of place $A$ are lifted to 3D with its depth, and the pose of a frame of place $B$ is solved by PnP with RANSAC. This gives the direction and distance of $B$ seen from $A$ and the rotation between the two scans, hence the exit frames in both directions. A place pair is accepted when the estimates of several frame pairs agree (bearing and scan rotation within $20^\circ$, distance within 35%, at least 40 PnP inliers from two frame pairs or 60 from one), and a pair is dropped when a nearer related place lies in the same direction. Unlike the FOE test, whose rotation search covers yaw and small pitch, PnP accepts any tilt and roll of the camera, e.g. on ramps or uneven ground.

## S4. COMPLETE RESULTS OF THE THREE SCENARIOS

Table IV of the main paper collects the main results. Tables S1 and S2 give the complete results of Scenarios 1 and 3. For Scenario 2, Table S3 gives the memory before and after the blind VLM, Table S4 the outcome of the VLM questions and Table S5 the recall split by the visibility rule. Table S6 shows three queries on the memory of Scenario 1; the route to the drone passes the edge $8 \rightarrow 7$, whose exit is wrong, and would need a correction at node 8. Table S7 follows ten instructions of Scenario 2 through the three server steps that precede driving (start recognition from the sweep, goal grounding, route planning): all nine reachable goals give a valid route with every exit within one frame, five as short as the true shortest route and four with a detour around a missing edge, and the goal in the unconnected bedroom group is reported as unreachable before the robot moves. Table S8 lists five example runs of the closed-loop evaluation in real environments; they drove 1.2–1.5 times the shortest path, and their goal errors (0.70–2.45 m) are larger than the means of the main evaluation (0.10–0.29 m), so the final distance to the goal depends strongly on the situation of a run.


\end{document}